%% file: iclr2027_conference.tex
\documentclass{article} 
\usepackage{iclr2027_conference,times}

\iclrfinalcopy          

\input{math_commands.tex}

\usepackage{hyperref}
\usepackage{url}
\usepackage{booktabs}
\usepackage{multirow}
\usepackage{graphicx}
\usepackage{array}
\usepackage{booktabs}
\usepackage{makecell}
\usepackage{amssymb}
\usepackage{graphicx}
\usepackage[table]{xcolor}

\usepackage[most]{tcolorbox}

\usepackage{seqsplit}

\usepackage{tabularx}
\usepackage{array}
\usepackage{booktabs}
\usepackage{makecell}

\usepackage{makecell}
\usepackage{pifont}
\usepackage[table]{xcolor}

\usepackage[most]{tcolorbox}
\usepackage{listings}

\usepackage{amsthm}

\newtcblisting{promptbox}[1]{
    enhanced,
    breakable,
    colback=gray!3,
    colframe=gray!60,
    boxrule=0.6pt,
    arc=2pt,
    title={#1},
    fonttitle=\bfseries,
    listing only,
    listing engine=listings,
    listing options={
        basicstyle=\ttfamily\footnotesize,
        breaklines=true,
        breakatwhitespace=false,
        columns=fullflexible,
        keepspaces=true,
        showstringspaces=false,
        upquote=true,
        aboveskip=0pt,
        belowskip=0pt
    },
    left=6pt,
    right=6pt,
    top=5pt,
    bottom=5pt
}

\title{
\makebox[0pt][r]{%
    \raisebox{-0.6\height}[0pt][0pt]{%
        \includegraphics[height=1.9cm]{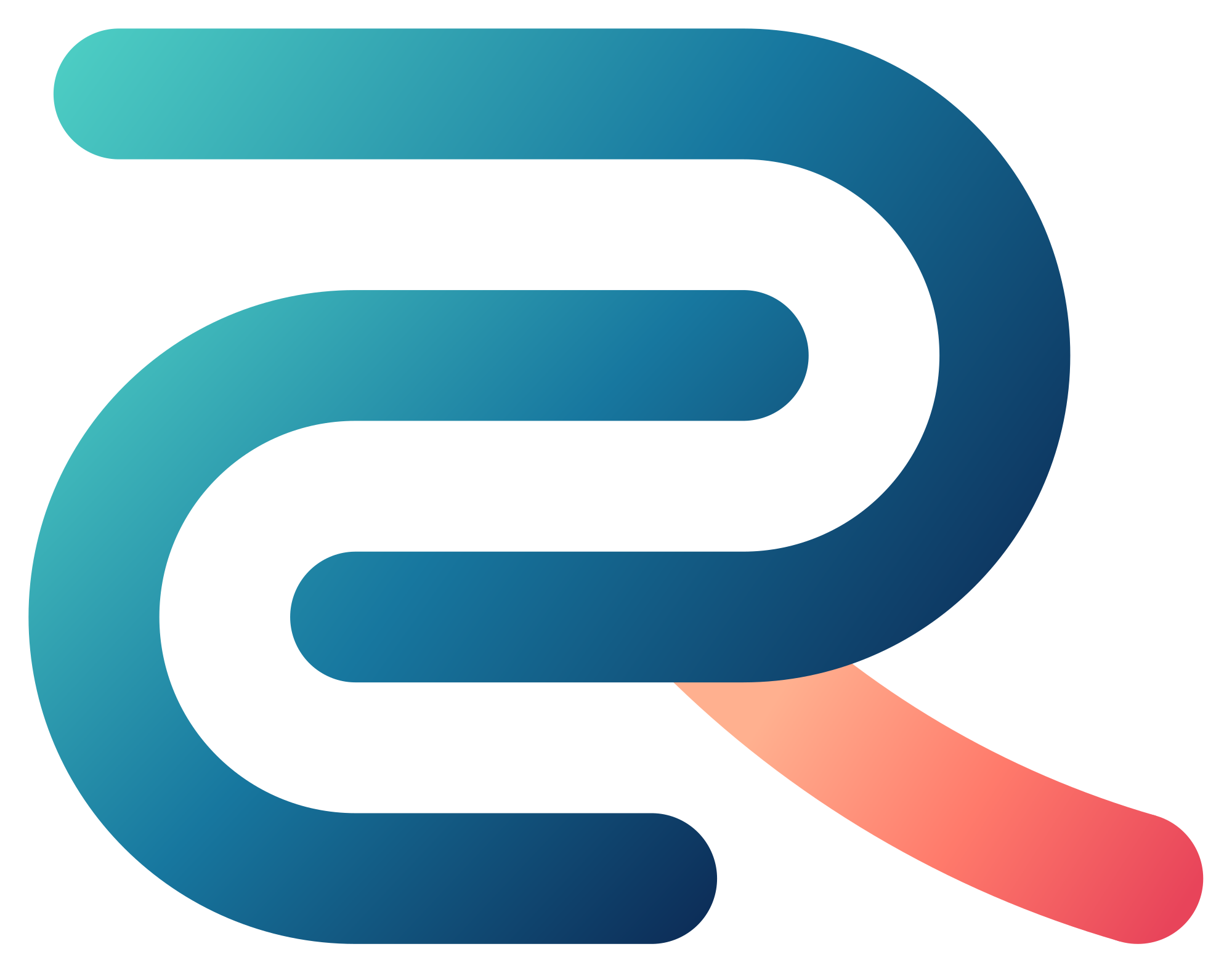}
    }\hspace{0.3cm}%
}%
AgentCR: Self-Improving Agentic Recommendation by Evolving Decision Competence}

\author{%
  \textbf{Wei Yang$^{1}$\thanks{Equal contribution.}, Zihan Lin$^{1}$\footnotemark[1],
  Yiqun Chen$^{2}$\footnotemark[1], Xiao Zhang$^{1}$, Rui Zhong$^{1}$, Jiaxin Mao$^{2}$,}\\
  \textbf{
  Cheng Chen$^{1}$, Huan Ren$^{1}$} \\
  $^{1}$Xiaohongshu Inc. \\
  $^{2}$Renmin University of China
}

\begin{document}

\maketitle
\lhead{Preprint}

\begin{abstract}
Agentic recommendation introduces explicit preference cognition, semantic reasoning, and multi-agent collaboration into recommender systems. However, richer user understanding does not necessarily translate into effective recommendations, exposing a fundamental gap between preference cognition and decision competence. We argue that self-improving agentic recommendation requires transforming behavioral experience into evolving decision capabilities. To this end, we propose \textbf{AgentCR}, an experience-driven multi-agent learning framework that closes the loop between collaborative decision-making and competence acquisition. AgentCR generates recommendation experiences and improves through two complementary learning pathways: \textit{reflective experience retention}, which distills behavioral experience into reusable preference knowledge and progressively evolves personalized cognition, and \textit{parametric experience internalization}, which transforms behavioral outcomes into prior-preserving decision supervision to evolve the ranking policy. By reintegrating the acquired competence into collaborative decision-making, AgentCR connects the evolution of what agents know with the improvement of how they decide, advancing agentic recommendation from experience accumulation toward experience-driven self-improvement. Comprehensive experiments across public and industrial datasets demonstrate the effectiveness and generality of AgentCR. Behavioral analyses further reveal that competence acquisition transforms aggressive ranking revision into selective intervention, substantially reducing harmful decisions while retaining the ability to correct existing recommendation errors. Code is available at \url{https://github.com/llm-ml/AgentCR.git}.
\end{abstract}

\section{Introduction}
\label{sec:intro}

Recent advances in large language models (LLMs) have given rise to \textit{agentic recommendation}~\cite{kim2024large,jiang2025large,shen2026agentic}, a promising paradigm that organizes recommendation as a collaborative process of preference cognition, semantic reasoning, and decision-making~\cite{lin2024bridging,wang2024recmind,wang2024macrec}. By coordinating specialized agents with complementary capabilities, agentic recommenders can explicitly interpret heterogeneous behavioral signals, reason over evolving user preferences, and reflect on previous recommendation outcomes~\cite{zhang2024agentcf,fang2024multi,huang2025recommender,chen2026memrec}. However, the transformative potential of agentic recommendation extends beyond enriching the reasoning process itself. Recommendation offers a distinctive setting for agentic learning, where successive user interactions provide naturally occurring behavioral feedback from which agents can refine their knowledge and improve their capabilities~\cite{tang2025interactive,wang2026self,li2026agenticrec}. This perspective invites a shift from viewing recommendation agents as static reasoning systems toward envisioning them as experience-driven, self-improving systems. Accordingly, we ask a fundamental question: \textit{Can agentic recommenders learn from their accumulated behavioral experience to become increasingly competent decision-makers?}

Answering this question requires distinguishing two fundamental aspects of recommendation intelligence: \textit{preference cognition}, which concerns what an agent knows about a user, and \textit{decision competence}, which refers to its ability to translate available knowledge and heterogeneous evidence into effective recommendation decisions. Although existing agentic recommenders have advanced preference understanding through memory, reflection, and collaborative reasoning~\cite{zhang2024agentcf,wang2024macrec,chen2026memrec,nguyen2026amem4rec}, richer cognition does not necessarily yield better decisions. Agents must reconcile potentially conflicting signals from historical preferences, emerging interests, item semantics, and collaborative priors~\cite{fang2024multi,shang2026agentrecbench,liu2022neural,huang2025comprehensive}. Our empirical observations reveal that even collaborative reasoning with larger LLM backbones can undermine established recommendation decisions without task-specific learning. This exposes a fundamental gap: \textit{knowing more about a user does not necessarily mean knowing better how to recommend to that user.} Bridging this gap requires agents to evolve not only what they know, but also how effectively they act upon what they know.

Recommendation experience offers a natural yet underexploited source of such improvement. We argue that behavioral experience carries two distinct forms of learning value: it reveals personalized knowledge about individual users while providing supervision for acquiring reusable decision competence across users. Realizing this potential requires moving beyond \textit{experience retention}, where past interactions are abstracted into evolving memory, toward \textit{experience internalization}, where behavioral experience is transformed into parametric decision-making capabilities. Although existing studies have explored memory refinement~\cite{shinn2023reflexion,chen2026memrec,nguyen2026amem4rec} and agent policy optimization~\cite{li2026agenticrec}, integrating these mechanisms into a unified learning process remains challenging. In particular, sparse implicit feedback neither validates the agent's underlying reasoning nor specifies a complete preference ordering over candidates~\cite{wang2020setrank,saito2020unbiased}, making reliable decision supervision non-trivial. The central challenge, therefore, is to transform incomplete behavioral experience into grounded learning signals while ensuring that the acquired decision competence remains aligned with evolving user cognition and informative collaborative priors.

To this end, we propose \textbf{AgentCR}, a self-improving multi-agent recommender that evolves its decision competence through closed-loop learning from behavioral experience. AgentCR first establishes a collaborative decision-making process that integrates structured preference cognition, item semantics, and collaborative priors into source-conditioned listwise reasoning. By replaying historical interactions, the system connects its recommendation decisions with observed behavioral outcomes and exploits the resulting experience through two complementary mechanisms. For \textit{experience retention}, AgentCR abstracts feedback-grounded reflections into reusable preference knowledge, enabling user cognition to evolve beyond raw interaction histories. For \textit{experience internalization}, it constructs conservative decision supervision that preserves informative ranking priors while correcting behavior-supported errors, transforming accumulated experience into parametric decision competence without imitating unverified reasoning traces. The learned decision policy is subsequently reintegrated into the original multi-agent architecture, closing the learning loop.

Our main contributions are summarized as follows:
\begin{itemize}
    \item We introduce an experience-driven perspective on self-improving agentic recommendation, distinguishing preference cognition from decision competence and highlighting the importance of transforming behavioral experience into reusable decision-making capabilities.

    \item We propose \textbf{AgentCR}, a closed-loop multi-agent learning framework that unifies collaborative reasoning, reflective experience retention, and behavior-grounded experience internalization to evolve user cognition and decision competence within a unified architecture.

    \item Comprehensive experiments on public and industrial datasets demonstrate the effectiveness of AgentCR, while extensive analyses reveal how experience-driven learning improves decision competence by reducing harmful interventions and enabling reliable ranking corrections.
\end{itemize}

\section{Related Work}
\label{sec:related_work}
Large language models have broadened the modeling capabilities of recommender systems by providing a unified language interface to represent users and items~\cite{yu2024ra,yang2024sequential,lin2025order}. Existing studies primarily follow two research directions. The first formulates recommendation as language generation or instruction following, transforming behavioral histories and item attributes into textual inputs, as exemplified by P5~\cite{geng2022recommendation}, TALLRec~\cite{bao2023tallrec}, LLM4Rec~\cite{zhu2024collaborative}, LLaRA~\cite{liao2024llara}, and RecGPT~\cite{jiang2025recgpt}. The second enhances conventional recommender architectures with semantic information, including text-enhanced sequential recommendation~\cite{hou2022towards,li2023text,hou2023learning,liu2023text} and collaborative--semantic representation learning~\cite{wei2024llmrec,ren2024representation,xi2024towards}. Recent studies further explore structured user behavior modeling and latent reasoning for recommendation~\cite{xia2025hierarchical,xia2026larec}. While these advances enrich recommendation representations and reasoning capabilities, our work focuses on how such capabilities can be translated into effective decision competence through behavioral experience. An extended discussion is provided in Appendix~\ref{app:rw_llm_rec}.

Recent studies have increasingly formulated recommendation as an agentic process involving interaction, reasoning, memory, and collaboration~\cite{wang2024recmind,huang2025towards,maragheh2025future,liu2026recoworld}. Interactive recommender agents~\cite{huang2025recommender,wang2023recagent,zhang2024generative,gao2023chat} integrate LLMs with user interaction and external recommendation tools, while AgentCF~\cite{zhang2024agentcf} and MACRec~\cite{wang2024macrec} introduce collaborative agent architectures for recommendation. Other studies investigate memory-enhanced personalization, reflective refinement, and feedback-driven preference alignment~\cite{chen2026memrec,nguyen2026amem4rec,gu2025r,xia2025trackrec}. More broadly, advances in multi-agent policy optimization and self-evolving LLMs demonstrate the potential of learning agentic capabilities through collaborative experience~\cite{yang2025learning,yang2025maestro,yang2026synco}. Complementing these efforts, \textsc{AgentCR} investigates how behavioral experience can be retained as personalized preference knowledge and internalized as reusable decision competence within a unified agentic recommendation framework. Further discussions are provided in Appendix~\ref{app:rw_agentic_rec}.

\section{Problem Formulation}
\label{sec:problem}

We formulate agentic recommendation as an experience-driven 
decision-making process. Let $\mathcal{U}$ and $\mathcal{I}$ 
denote the user and item sets, respectively. At interaction 
step $t$, an agentic recommender constructs a preference 
state $s_{u,t}$ from the historical interactions $H_{u,t}$ 
and accumulated reflective memory $\mathcal{M}_{u,t}$ of 
user $u$. Given an ordered candidate list $C_{u,t}$ 
retrieved by a source recommender and the corresponding 
item metadata $X_{u,t}$, the recommendation decision is 
formulated as
\begin{equation}
    s_{u,t} = \Phi(H_{u,t}, \mathcal{M}_{u,t}), \quad
    \pi_{u,t} = f_{\theta}(s_{u,t}, C_{u,t}, X_{u,t}),
\end{equation}
where $\Phi$ constructs the preference state and 
$f_{\theta}$ denotes the parameterized decision policy 
that produces a permutation $\pi_{u,t}$ of the candidate 
list. The source ordering provides an informative yet 
imperfect collaborative prior.

Once the subsequent user interaction $y_{u,t}$ is observed, 
we define a \textit{recommendation experience} as
\begin{equation}
    e_{u,t} = (s_{u,t}, C_{u,t}, X_{u,t}, 
    \pi_{u,t}, y_{u,t}).
\end{equation}
Unlike raw behavioral histories, recommendation experiences 
connect preference cognition and decision contexts with 
agent-generated decisions and observed behavioral outcomes.

\noindent\textbf{Experience-Driven Self-Improvement.}
Given an initial agentic recommender 
$\mathcal{A}_{\theta,\mathcal{M}}$ and a collection of 
recommendation experiences $\mathcal{E}$, our objective 
is to obtain an improved system through
\begin{equation}
    \mathcal{A}_{\theta,\mathcal{M}}
    \xrightarrow{\;\mathcal{E}\;}
    \mathcal{A}_{\theta^{\star},\mathcal{M}^{\star}},
\end{equation}
such that its expected recommendation utility on held-out 
interactions is improved. This formulation encompasses 
both \textit{experience retention}, which refines explicit 
preference knowledge, and \textit{experience internalization}, 
which acquires reusable decision competence through 
parametric learning. In this work, recommendation 
experiences are constructed through offline behavioral 
replay. A complete formulation is provided in 
Appendix~\ref{app:problem_formulation}.

\begin{figure*}[t]
    \centering
    \includegraphics[width=\textwidth]{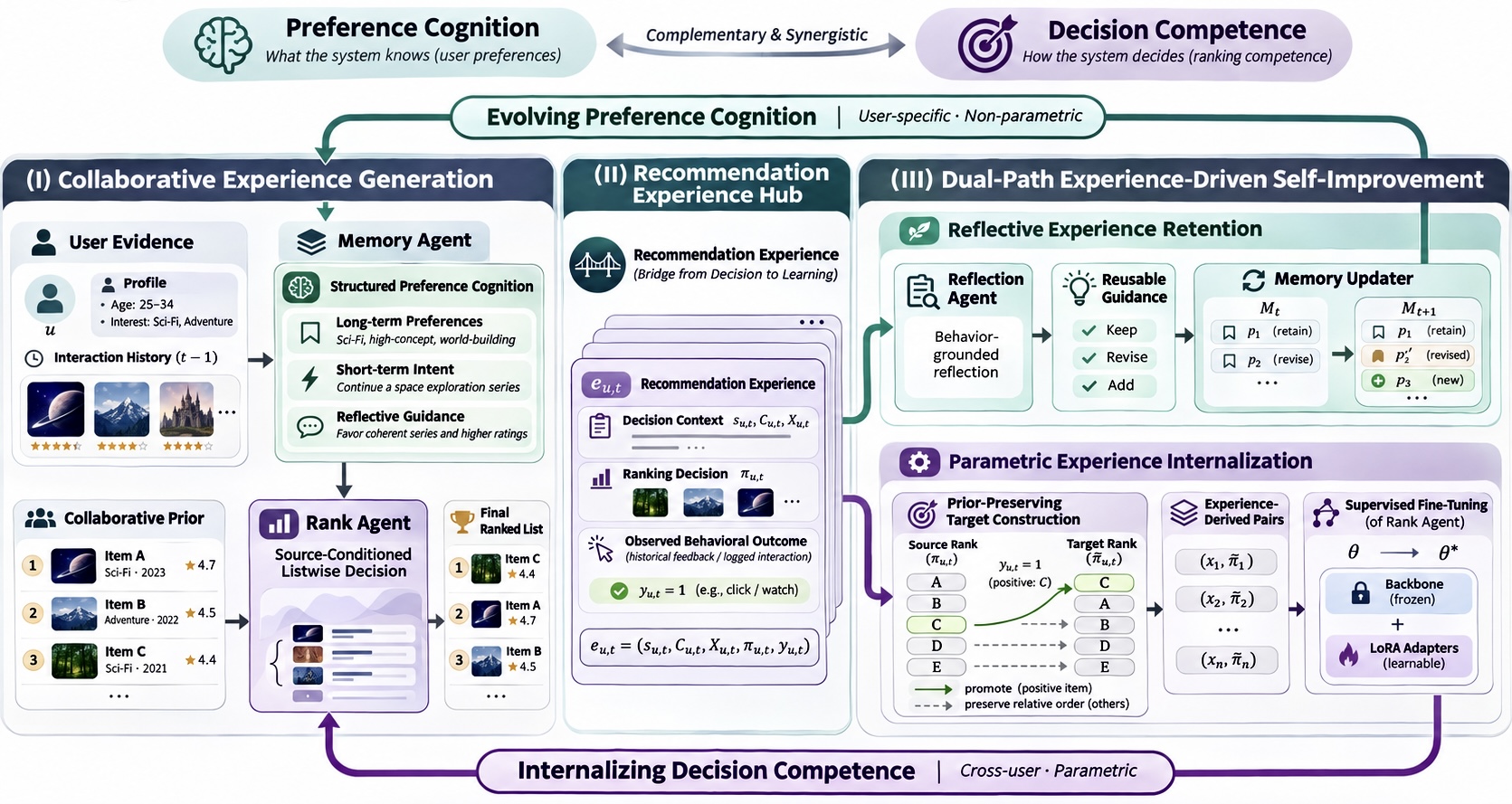}
    \caption{
\textbf{Overview of \textsc{AgentCR}.}
\textsc{AgentCR} transforms recommendation experience into personalized preference knowledge and reusable decision competence through three interconnected processes.
In \emph{Collaborative Experience Generation}, the Memory Agent constructs structured preference cognition, while the Rank Agent integrates personalized knowledge and collaborative priors to generate ranking decisions.
In \emph{Reflective Experience Retention}, the Reflection Agent abstracts reusable preference guidance from behavioral outcomes to evolve user-specific memory.
In \emph{Parametric Experience Internalization}, behavior-grounded experiences are transformed into prior-preserving ranking targets to optimize the shared decision policy.
These processes enable recommendation agents to evolve both \emph{what they know} and \emph{how they decide} through behavioral experience.
}
\label{fig:agentcr}
    \label{fig:agent_r_overview}
\end{figure*}

\section{Methodology}
\label{sec:method}

\textbf{AgentCR} 
instantiates experience-driven agentic self-improvement through 
three interconnected mechanisms: \textit{collaborative experience 
generation}, which organizes preference cognition and recommendation 
decision-making into grounded learning experiences; 
\textit{reflective experience retention}, which abstracts behavioral 
feedback into evolving personalized knowledge; and 
\textit{parametric experience internalization}, which transforms 
accumulated experiences into reusable decision competence. 
By reintegrating the learned decision policy into the original 
multi-agent architecture, AgentCR establishes a closed learning 
loop in which behavioral experience informs both what the system 
knows about users and how it acts upon that knowledge.

\subsection{Collaborative Experience Generation}
\label{sec:experience_generation}

To support experience-driven learning, \textsc{AgentCR} transforms historical user interactions into structured recommendation experiences that associate preference cognition and decision context with recommendation decisions and observed behavioral outcomes. This process is realized through collaboration between the Memory Agent and the Rank Agent.

\noindent\textbf{Structured Preference Cognition.} Rather than directly reasoning over fragmented behavioral histories, the Memory Agent consolidates historical interactions, user profiles, and previously retained experience into a structured preference state:
\begin{equation}
    \begin{aligned}
        s_{u,t}
        &=
        \operatorname{Memory}
        (H_{u,t},P_u,\mathcal{M}_{u,t})\\
        &=
        (m_{u,t},q_{u,t},z_{u,t}),
    \end{aligned}
    \label{eq:memory_agent}
\end{equation}
where $m_{u,t}$ captures long-term preference knowledge, $q_{u,t}$ represents short-term intentions, and $z_{u,t}$ encodes experience-derived reflective guidance. By explicitly incorporating retained knowledge from previous experiences, the preference state serves as an evolving cognitive context rather than a static summary of historical behaviors.

\noindent\textbf{Source-Conditioned Decision-Making.} The Rank Agent translates structured preference cognition into recommendation decisions by jointly considering personalized knowledge, item semantics, and collaborative ranking priors. Given the source-ordered candidate list $C_{u,t}$, its rank mapping $\rho_{u,t}$, and candidate metadata $X_{u,t}$, the decision context is constructed as
\begin{equation}
    x_{u,t}
    =
    \operatorname{Serialize}
    (s_{u,t},C_{u,t},\rho_{u,t},X_{u,t}).
    \label{eq:decision_context}
\end{equation}
Conditioned on this context, the Rank Agent generates a complete listwise permutation:
\begin{equation}
    \pi_{u,t}
    =
    \operatorname{Rank}_{\theta}(x_{u,t}),
    \quad
    \pi_{u,t}\in\operatorname{Perm}(C_{u,t}).
    \label{eq:rank_agent}
\end{equation}
The source ordering serves as contextual decision evidence rather than a numerical scoring function, enabling the agent to reason comparatively over competing candidates without explicit score fusion. This listwise formulation establishes a unified decision interface for collaborative inference and subsequent parametric learning.

\noindent\textbf{Behavior-Grounded Experience Construction.} During chronological behavioral replay, the observed user interaction $y_{u,t}$ is revealed to the learning process after the recommendation decision, forming a structured experience:
\begin{equation}
    e_{u,t}
    =
    \left(
        \underbrace{s_{u,t},C_{u,t},X_{u,t}}
        _{\text{Decision Context}},
        \underbrace{\pi_{u,t}}_{\text{Decision}},
        \underbrace{y_{u,t}}_{\text{Outcome}}
    \right).
    \label{eq:experience_construction}
\end{equation}
Each experience connects what the agent knows, how it decides, and the subsequently observed behavioral outcome, providing complementary learning signals for refining personalized knowledge and acquiring reusable decision competence. Detailed formulations and implementation procedures are provided in Appendix~\ref{app:experience_generation}.

\subsection{Reflective Experience Retention}
\label{sec:experience_retention}

Beyond revealing individual user interactions, recommendation experiences provide behavioral evidence for refining the preference knowledge underlying agentic decisions. \textsc{AgentCR} therefore introduces a reflective experience retention mechanism that abstracts reusable knowledge from individual experiences and incorporates it into evolving preference memory.

\noindent\textbf{Behavior-Grounded Reflection.} Given a recommendation experience $e_{u,t}$, the Reflection Agent retrospectively examines the relationship between preference cognition, the generated ranking, and the observed behavioral outcome. Formally, it produces a structured reflection:
\begin{equation}
    \begin{aligned}
        \delta_{u,t}
        &=
        \operatorname{Reflect}(e_{u,t})\\
        &=
        (d_{u,t},\ell_{u,t},g_{u,t},o_{u,t}),
    \end{aligned}
    \label{eq:structured_reflection}
\end{equation}
where $d_{u,t}$ denotes the diagnosis type, $\ell_{u,t}$ characterizes the listwise outcome, $g_{u,t}$ represents reusable preference guidance, and $o_{u,t}$ specifies memory update operations. By examining the agent-generated decision relative to both the source ranking and the observed outcome, the Reflection Agent identifies successful decision preservation, error correction, harmful interventions, and unresolved errors, providing behavioral evidence for refining existing preference knowledge.

\noindent\textbf{Reusable Knowledge Abstraction.} To retain knowledge beyond individual recommendation instances, the Reflection Agent abstracts its diagnostic findings into reusable preference guidance:
\begin{equation}
    g_{u,t}
    =
    \operatorname{Abstract}
    (e_{u,t},d_{u,t},\ell_{u,t}).
    \label{eq:knowledge_abstraction}
\end{equation}
Rather than memorizing the observed positive item or instance-specific corrections, this process extracts contextual preference patterns and guidance for reconciling competing recommendation evidence. For example, an unsuccessful decision potentially associated with overemphasizing persistent interests may motivate greater attention to recent behavioral patterns in similar contexts. Such abstraction enables retained experience to inform subsequent decisions involving different candidates.

\noindent\textbf{Reflective Memory Evolution.} The extracted guidance is translated into structured memory update operations and consolidated by a deterministic Memory Updater:
\begin{equation}
    \begin{aligned}
        o_{u,t}
        &=
        \operatorname{PlanUpdate}(s_{u,t},g_{u,t}),\\
        \mathcal{M}_{u,t+1}
        &=
        \operatorname{Update}(\mathcal{M}_{u,t},o_{u,t}).
    \end{aligned}
    \label{eq:reflective_memory_update}
\end{equation}
The updater filters redundant or low-confidence guidance and reconciles new knowledge with existing memory. The updated memory subsequently informs preference-state construction at step $t+1$, following Eq.~\eqref{eq:memory_agent}. Through chronological experience retention, \textsc{AgentCR} progressively refines explicit preference knowledge without modifying model parameters. This non-parametric learning pathway is complemented by parametric experience internalization, which improves the competence of the policy responsible for acting upon such knowledge. Detailed formulations are provided in Appendix~\ref{app:experience_retention}.

\subsection{Parametric Experience Internalization}
\label{sec:experience_internalization}

While reflective experience retention enriches the explicit knowledge available to the agentic recommender, it does not directly improve the decision policy acting upon such knowledge. To acquire reusable decision competence across users and recommendation contexts, \textsc{AgentCR} further internalizes accumulated behavioral experience into the parameters of the Rank Agent.

\noindent\textbf{Behavior-Grounded Supervision.} A central challenge of experience internalization is that sparse behavioral feedback neither specifies a complete preference ordering nor validates the agent's underlying reasoning. Rather than imitating potentially unsupported agent-generated decisions, \textsc{AgentCR} derives supervision directly from observed behavioral outcomes. Given a recommendation experience $e_{u,t}$, we define the experience-to-supervision mapping as
$
    \mathcal{T}(e_{u,t})
    =
    (x_{u,t},\widetilde{\pi}_{u,t}),
    \label{eq:experience_to_supervision}
$
where $x_{u,t}$ denotes the original decision context and $\widetilde{\pi}_{u,t}$ denotes a behavior-grounded ranking target. The observed outcome is used to construct the supervision target without being exposed as feedback in the corresponding decision input.

\noindent\textbf{Prior-Preserving Decision Construction.} Since a single observed interaction does not determine the relative preferences among unobserved candidates, we exploit the source ranking as a structural prior. For experiences where $y_{u,t}\in C_{u,t}$, the target ranking is constructed by satisfying the observed behavioral constraint while minimizing deviations from the collaborative prior:
\begin{equation}
    \widetilde{\pi}_{u,t}
    =
    \underset{
        \substack{
            \pi\in\operatorname{Perm}(C_{u,t})\\
            \pi_1=y_{u,t}
        }
    }{\arg\min}
    D_{\mathrm{K}}(\pi,C_{u,t}),
    \label{eq:prior_preserving_objective}
\end{equation}
where $D_{\mathrm{K}}$ denotes the Kendall distance between two rankings. This objective admits a deterministic solution:
$
    \widetilde{\pi}_{u,t}
    =
    (y_{u,t})\oplus C_{u,t}^{\setminus y_{u,t}},
    \label{eq:prior_preserving_target}
$
where $\oplus$ denotes list concatenation and $C_{u,t}^{\setminus y_{u,t}}$ retains the original relative ordering of all remaining candidates. This construction preserves source-correct decisions and corrects recoverable source errors without arbitrarily imposing additional preference relations. Importantly, the retained ordering serves as an informative structural prior rather than verified behavioral supervision.

\noindent\textbf{Parametric Competence Learning.} Applying the above construction to accumulated recommendation experiences yields an experience-derived supervision dataset:
\begin{equation}
    \mathcal{D}_{\mathrm{int}}
    =
    \left\{
        (x_{u,t},\widetilde{a}_{u,t})
        \mid
        e_{u,t}\in\mathcal{E},\
        y_{u,t}\in C_{u,t}
    \right\},
    \label{eq:internalization_dataset}
\end{equation}
where $\widetilde{a}_{u,t}=\operatorname{Format}(\widetilde{\pi}_{u,t})$ represents the serialized ranking target. The Rank Agent is optimized through the standard autoregressive learning objective:
\begin{equation}
    \mathcal{L}_{\mathrm{int}}(\theta)
    =
    -
    \sum_{(x,\widetilde{a})\in\mathcal{D}_{\mathrm{int}}}
    \sum_{j=1}^{|\widetilde{a}|}
    \log p_{\theta}
    (\widetilde{a}_{j}\mid x,\widetilde{a}_{<j}).
    \label{eq:internalization_loss}
\end{equation}
Unlike user-specific knowledge retained in reflective memory, parametric learning operates over experiences accumulated across users, targeting reusable decision patterns rather than individual recommendation corrections.

\noindent\textbf{Reintegrating Learned Competence.} The optimized Rank Agent is subsequently reintegrated into the original collaborative architecture:
$
    \pi_{u,t}^{\star}
    =
    \operatorname{Rank}_{\theta^{\star}}
    (x_{u,t}),
    \label{eq:evolved_decision_policy}
$
where $\theta^{\star}$ denotes the optimized ranking-policy parameters. Only the Rank Agent is optimized, while the remaining components retain their original functions. By maintaining a consistent decision interface, \textsc{AgentCR} enables the learned policy to act directly upon experience-refined preference states. Reflective retention and parametric internalization thus provide complementary mechanisms for accumulating personalized knowledge and acquiring reusable decision competence. Detailed formulations are provided in Appendix~\ref{app:experience_internalization}.

\section{Experiments}
\label{sec:exp}

\paragraph{Experimental Setup.} We evaluate \textsc{AgentCR} on four recommendation datasets, including three public Amazon datasets (CDs \& Vinyl, Kindle Store, and Grocery and Gourmet Food) and an industrial dataset collected from a real-world recommendation platform. All methods follow the same chronological leave-one-out protocol under two complementary evaluation settings: \emph{real retrieved-list}, which evaluates decision-making over the original SASRec top-10 candidates on recall-hit users, and \emph{CF-hard}, which examines discrimination among one observed positive item and nine collaborative hard negatives across all test users. All methods operate on identical candidate lists within each setting. We compare \textsc{AgentCR} against fourteen representative baselines covering collaborative filtering, sequential recommendation, text-enhanced recommendation, LLM-based recommendation, and agentic recommendation. To investigate experience-driven competence acquisition, we evaluate both prompt-only \textsc{AgentCR} and its experience-trained counterpart. Unless otherwise specified, all agents use Qwen3-8B, with the Rank Agent optimized through experience-derived LoRA fine-tuning. We report Recall@$k$ and NDCG@$k$ for $k\in\{1,3,5\}$, complemented by fine-grained analyses of recommendation decision behaviors. Complete dataset statistics, baseline configurations, implementation details, and evaluation protocols are provided in Appendix~\ref{app:experimental_setup}.

\subsection{RQ1: Overall Recommendation Effectiveness}
\label{subsec:rq1_effectiveness}

\noindent\textbf{Decision Refinement over Naturally Retrieved Candidates.} As shown in Table~\ref{tab:real_retrieved_results}, \textsc{AgentCR}$_{\mathrm{SFT}}$ achieves the highest R@1 across all four datasets, outperforming the strongest external baselines by 3.50, 2.84, 4.04, and 2.91 percentage points on Industrial, CDs, Kindle, and Grocery, respectively. It also achieves the best R@3 and N@3 on three datasets, demonstrating improvements beyond top-1 recommendation accuracy. Notably, despite access to structured preference knowledge, item semantics, and collaborative priors, \textsc{AgentCR}$_{\mathrm{prompt}}$ underperforms the original SASRec ranking in top-1 accuracy on Industrial and CDs. This contrast reveals that access to informative recommendation evidence does not necessarily translate into effective decision-making. By internalizing behavioral experience, \textsc{AgentCR} learns to better utilize the available evidence, consistently improving top-1 recommendation effectiveness across diverse recommendation domains. The statistical reliability of these improvements over SASRec is further established in Appendix~\ref{app:statistical_significance}.

\noindent\textbf{Preference Discrimination among Collaborative Hard Negatives.} Table~\ref{tab:cf_hard_results} reveals more pronounced improvements when the agent must distinguish the observed positive item from competitive collaborative negatives. \textsc{AgentCR}$_{\mathrm{SFT}}$ consistently outperforms all compared methods across four datasets and all reported metrics, achieving absolute R@1 improvements of 13.42, 27.56, 24.97, and 35.91 percentage points over the strongest external baselines, respectively. The substantial improvements over its prompt-only counterpart further demonstrate that experience internalization enhances not only the refinement of existing recommendation decisions but also the discrimination among challenging alternatives. These complementary results suggest that the acquired decision competence extends beyond retaining informative collaborative rankings to effectively resolving conflicts between competing candidates. Additional validity analyses confirm the substantial dependence of the CF-hard results on candidate semantics (Appendix~\ref{app:cfhard_sanity}). Given its deliberately challenging candidate construction, CF-hard provides a controlled assessment of preference discrimination rather than a direct estimate of deployment-level improvements.

\begin{table*}[t]
\centering
\scriptsize
\setlength{\tabcolsep}{2.4pt}
\renewcommand{\arraystretch}{1.08}
\caption{Recommendation effectiveness under the real retrieved-list setting, evaluating the ability to refine naturally retrieved candidate rankings. All methods rerank identical SASRec top-10 candidate lists without manually inserting the positive item. Results are reported on recall-hit users. \textsc{AgentCR}$_{\text{P}}$ and \textsc{AgentCR}$_{\text{S}}$ denote the prompt-only and experience-trained (SFT) variants, respectively. The best results are highlighted in bold.}
\label{tab:real_retrieved_results}
\resizebox{\textwidth}{!}{%
\begin{tabular}{ll*{16}{c}}
\toprule
\multirow{2}{*}{\textbf{Dataset}}
& \multirow{2}{*}{\textbf{Metric}}
& \multicolumn{6}{c}{\textbf{CF Models}}
& \multicolumn{2}{c}{\textbf{Text CF}}
& \multicolumn{4}{c}{\textbf{LLM Rec}}
& \multicolumn{2}{c}{\textbf{Agentic Rec}}
& \multicolumn{2}{c}{\textbf{Ours}}\\
\cmidrule(lr){3-8}
\cmidrule(lr){9-10}
\cmidrule(lr){11-14}
\cmidrule(lr){15-16}
\cmidrule(lr){17-18}
&
& \textbf{BPR}
& \textbf{LightGCN}
& \textbf{GRU4Rec}
& \textbf{BERT4Rec}
& \textbf{NeuMF}
& \textbf{SASRec}
& \textbf{VQ-Rec}
& \textbf{TASTE}
& \textbf{P5}
& \textbf{LLM4Rec}
& \textbf{RLMRec}
& \textbf{LLMRec}
& \textbf{MACRec}
& \textbf{AgentCF}
& \textbf{\textsc{AgentCR}$_{\mathrm{P}}$}
& \textbf{\textsc{AgentCR}$_{\mathrm{S}}$} \\
\midrule
Industrial & R@1
& 0.2291 & 0.1923 & 0.2879 & 0.1799 & 0.2383 & \underline{0.2939}
& 0.2568 & 0.2018 & 0.2090 & 0.2663 & 0.2529 & 0.2487
& 0.1609 & 0.1870 & 0.2538 & \textbf{0.3289} \\
Industrial & R@3
& 0.5194 & 0.4369 & 0.5675 & 0.4212 & 0.5260 & 0.5675
& 0.5286 & 0.4814 & 0.4589 & \underline{0.5809} & 0.5390 & 0.5387
& 0.4108 & 0.4399 & 0.5162 & \textbf{0.5895} \\
Industrial & N@1
& 0.2291 & 0.1923 & 0.2879 & 0.1799 & 0.2383 & \underline{0.2939}
& 0.2568 & 0.2018 & 0.2090 & 0.2663 & 0.2529 & 0.2487
& 0.1609 & 0.1870 & 0.2538 & \textbf{0.3289} \\
Industrial & N@3
& 0.3954 & 0.3333 & 0.4486 & 0.3176 & 0.4042 & \underline{0.4520}
& 0.4138 & 0.3622 & 0.3520 & 0.4473 & 0.4179 & 0.4152
& 0.3050 & 0.3325 & 0.4049 & \textbf{0.4794} \\

\midrule
CDs & R@1
& 0.1650 & 0.1826 & 0.1719 & 0.1318 & 0.1357 & \underline{0.2568}
& 0.2510 & 0.2021 & 0.1172 & 0.1650 & 0.1504 & 0.1504
& 0.2070 & 0.1699 & 0.2256 & \textbf{0.2852} \\
CDs & R@3
& 0.3955 & 0.4307 & 0.4180 & 0.3486 & 0.3711 & \underline{0.5156}
& 0.5154 & 0.4824 & 0.3486 & 0.4131 & 0.3828 & 0.3975
& 0.4463 & 0.4180 & 0.4844 & \textbf{0.5195} \\
CDs & N@1
& 0.1650 & 0.1826 & 0.1719 & 0.1318 & 0.1357 & \underline{0.2568}
& 0.2510 & 0.2021 & 0.1172 & 0.1650 & 0.1504 & 0.1504
& 0.2070 & 0.1699 & 0.2256 & \textbf{0.2852} \\
CDs & N@3
& 0.2968 & 0.3263 & 0.3119 & 0.2560 & 0.2689 & 0.4043
& \underline{0.4072} & 0.3648 & 0.2472 & 0.3071 & 0.2832 & 0.2921
& 0.3462 & 0.3102 & 0.3734 & \textbf{0.4173} \\

\midrule
Kindle & R@1
& 0.1510 & 0.2631 & 0.2466 & 0.1211 & 0.1794 & 0.3333
& 0.3214 & 0.3901 & 0.2033 & 0.2108 & 0.1973 & 0.2272
& 0.2601 & 0.2436 & \underline{0.3991} & \textbf{0.4305} \\
Kindle & R@3
& 0.4096 & 0.5680 & 0.5321 & 0.3468 & 0.4215 & 0.6009
& 0.6383 & \underline{0.6591} & 0.4350 & 0.5022 & 0.4843 & 0.4933
& 0.5546 & 0.5202 & \textbf{0.6726} & 0.6353 \\
Kindle & N@1
& 0.1510 & 0.2631 & 0.2466 & 0.1211 & 0.1794 & 0.3333
& 0.3214 & 0.3901 & 0.2033 & 0.2108 & 0.1973 & 0.2272
& 0.2601 & 0.2436 & \underline{0.3991} & \textbf{0.4305} \\
Kindle & N@3
& 0.2994 & 0.4371 & 0.4109 & 0.2498 & 0.3177 & 0.4890
& 0.5049 & 0.5341 & 0.3373 & 0.3774 & 0.3610 & 0.3796
& 0.4316 & 0.4015 & \textbf{0.5574} & \underline{0.5485} \\

\midrule
Grocery & R@1
& 0.1768 & 0.1840 & 0.1719 & 0.1380 & 0.1429 & 0.1961
& \underline{0.2276} & 0.2179 & 0.1138 & 0.1477 & 0.2131 & 0.1768
& 0.1332 & 0.1646 & 0.2034 & \textbf{0.2567} \\
Grocery & R@3
& 0.4165 & 0.4140 & 0.4189 & 0.3826 & 0.3438 & 0.4697
& \underline{0.4843} & 0.4213 & 0.3148 & 0.3656 & 0.4504 & 0.4068
& 0.3584 & 0.3850 & 0.4552 & \textbf{0.4867} \\
Grocery & N@1
& 0.1768 & 0.1840 & 0.1719 & 0.1380 & 0.1429 & 0.1961
& \underline{0.2276} & 0.2179 & 0.1138 & 0.1477 & 0.2131 & 0.1768
& 0.1332 & 0.1646 & 0.2034 & \textbf{0.2567} \\
Grocery & N@3
& 0.3106 & 0.3146 & 0.3087 & 0.2777 & 0.2563 & 0.3532
& \underline{0.3740} & 0.3351 & 0.2266 & 0.2731 & 0.3463 & 0.3098
& 0.2648 & 0.2910 & 0.3490 & \textbf{0.3882} \\

\bottomrule
\end{tabular}%
}
\end{table*}

\begin{table*}[t]
\centering
\scriptsize
\setlength{\tabcolsep}{2.4pt}
\renewcommand{\arraystretch}{1.08}
\caption{Recommendation effectiveness under the CF-hard setting, evaluating preference discrimination among competitive candidates. Each candidate list contains one observed positive item and nine collaborative hard negatives selected by SASRec. Results are reported on all test users. \textsc{AgentCR}$_{\text{P}}$ and \textsc{AgentCR}$_{\text{S}}$ denote the prompt-only and experience-trained (SFT) variants, respectively. The best results are highlighted in bold.}
\label{tab:cf_hard_results}
\resizebox{\textwidth}{!}{%
\begin{tabular}{ll*{16}{c}}
\toprule
\multirow{2}{*}{\textbf{Dataset}}
& \multirow{2}{*}{\textbf{Metric}}
& \multicolumn{6}{c}{\textbf{CF Models}}
& \multicolumn{2}{c}{\textbf{Text CF}}
& \multicolumn{4}{c}{\textbf{LLM Rec}}
& \multicolumn{2}{c}{\textbf{Agentic Rec}}
& \multicolumn{2}{c}{\textbf{Ours}}\\
\cmidrule(lr){3-8}
\cmidrule(lr){9-10}
\cmidrule(lr){11-14}
\cmidrule(lr){15-16}
\cmidrule(lr){17-18}
&
& \textbf{BPR}
& \textbf{LightGCN}
& \textbf{GRU4Rec}
& \textbf{BERT4Rec}
& \textbf{NeuMF}
& \textbf{SASRec}
& \textbf{VQ-Rec}
& \textbf{TASTE}
& \textbf{P5}
& \textbf{LLM4Rec}
& \textbf{RLMRec}
& \textbf{LLMRec}
& \textbf{MACRec}
& \textbf{AgentCF}
& \textbf{\textsc{AgentCR}$_{\mathrm{P}}$}
& \textbf{\textsc{AgentCR}$_{\mathrm{S}}$} \\
\midrule
Industrial & R@1
& 0.0667 & 0.0735 & 0.0621 & 0.0440 & 0.0751 & 0.0548
& 0.0557 & 0.0810 & 0.0627 & 0.0830 & 0.0821 & 0.0828
& 0.1265 & 0.1430 & \underline{0.1818} & \textbf{0.2772} \\
Industrial & R@3
& 0.1768 & 0.1993 & 0.1371 & 0.1175 & 0.1999 & 0.1056
& 0.1297 & 0.1859 & 0.1589 & 0.2128 & 0.2165 & 0.2111
& 0.2990 & 0.3363 & \underline{0.3757} & \textbf{0.4656} \\
Industrial & N@1
& 0.0667 & 0.0735 & 0.0621 & 0.0440 & 0.0751 & 0.0548
& 0.0557 & 0.0810 & 0.0627 & 0.0830 & 0.0821 & 0.0828
& 0.1265 & 0.1430 & \underline{0.1818} & \textbf{0.2772} \\
Industrial & N@3
& 0.1292 & 0.1449 & 0.1047 & 0.0855 & 0.1461 & 0.0840
& 0.0980 & 0.1405 & 0.1172 & 0.1569 & 0.1583 & 0.1556
& 0.2246 & 0.2533 & \underline{0.2923} & \textbf{0.3858} \\

\midrule
CDs & R@1
& 0.0703 & 0.0738 & 0.0461 & 0.0560 & 0.0637 & 0.0276
& 0.0365 & 0.0715 & 0.0759 & 0.0611 & 0.0695 & 0.0912
& 0.1307 & 0.0794 & \underline{0.1891} & \textbf{0.4063} \\
CDs & R@3
& 0.1867 & 0.1984 & 0.1324 & 0.1594 & 0.1828 & 0.0577
& 0.0999 & 0.1897 & 0.2121 & 0.1783 & 0.1876 & 0.2269
& 0.2792 & 0.2031 & \underline{0.3595} & \textbf{0.5490} \\
CDs & N@1
& 0.0703 & 0.0738 & 0.0461 & 0.0560 & 0.0637 & 0.0276
& 0.0365 & 0.0715 & 0.0759 & 0.0611 & 0.0695 & 0.0912
& 0.1307 & 0.0794 & \underline{0.1891} & \textbf{0.4063} \\
CDs & N@3
& 0.1360 & 0.1448 & 0.0951 & 0.1144 & 0.1307 & 0.0449
& 0.0724 & 0.1389 & 0.1528 & 0.1272 & 0.1363 & 0.1684
& 0.2156 & 0.1494 & \underline{0.2867} & \textbf{0.4880} \\

\midrule
Kindle & R@1
& 0.1037 & 0.1737 & 0.0542 & 0.0819 & 0.0885 & 0.0153
& 0.0978 & 0.1776 & 0.0607 & 0.0914 & 0.1220 & 0.1300
& \underline{0.1851} & 0.1847 & 0.1847 & \textbf{0.4348} \\
Kindle & R@3
& 0.2353 & 0.3535 & 0.1571 & 0.2001 & 0.2149 & 0.0267
& 0.2361 & 0.3260 & 0.1795 & 0.2235 & 0.2833 & 0.2723
& 0.3698 & \underline{0.3830} & 0.3707 & \textbf{0.5692} \\
Kindle & N@1
& 0.1037 & 0.1737 & 0.0542 & 0.0819 & 0.0885 & 0.0153
& 0.0978 & 0.1776 & 0.0607 & 0.0914 & 0.1220 & 0.1300
& \underline{0.1851} & 0.1847 & 0.1847 & \textbf{0.4348} \\
Kindle & N@3
& 0.1783 & 0.2765 & 0.1122 & 0.1489 & 0.1599 & 0.0219
& 0.1764 & 0.2621 & 0.1278 & 0.1665 & 0.2138 & 0.2111
& 0.2907 & \underline{0.2982} & 0.2911 & \textbf{0.5115} \\

\midrule
Grocery & R@1
& 0.0359 & 0.0334 & 0.0223 & 0.0243 & 0.0329 & 0.0052
& 0.0284 & 0.0558 & 0.0429 & 0.0363 & 0.0477 & 0.0573
& 0.1439 & 0.1381 & \underline{0.1840} & \textbf{0.5030} \\
Grocery & R@3
& 0.0968 & 0.0944 & 0.0687 & 0.0679 & 0.0905 & 0.0127
& 0.0775 & 0.1470 & 0.1279 & 0.1044 & 0.1303 & 0.1485
& 0.3169 & 0.3267 & \underline{0.3707} & \textbf{0.6225} \\
Grocery & N@1
& 0.0359 & 0.0334 & 0.0223 & 0.0243 & 0.0329 & 0.0052
& 0.0284 & 0.0558 & 0.0429 & 0.0363 & 0.0477 & 0.0573
& 0.1439 & 0.1381 & \underline{0.1840} & \textbf{0.5030} \\
Grocery & N@3
& 0.0702 & 0.0678 & 0.0482 & 0.0487 & 0.0653 & 0.0095
& 0.0561 & 0.1072 & 0.0907 & 0.0747 & 0.0942 & 0.1089
& 0.2423 & 0.2458 & \underline{0.2911} & \textbf{0.5710} \\

\bottomrule
\end{tabular}%
}
\end{table*}

\subsection{RQ2: Experience-Driven Competence Acquisition}
\label{subsec:rq5_scaling}

\begin{figure}[t]
\centering
\includegraphics[width=0.7\linewidth]{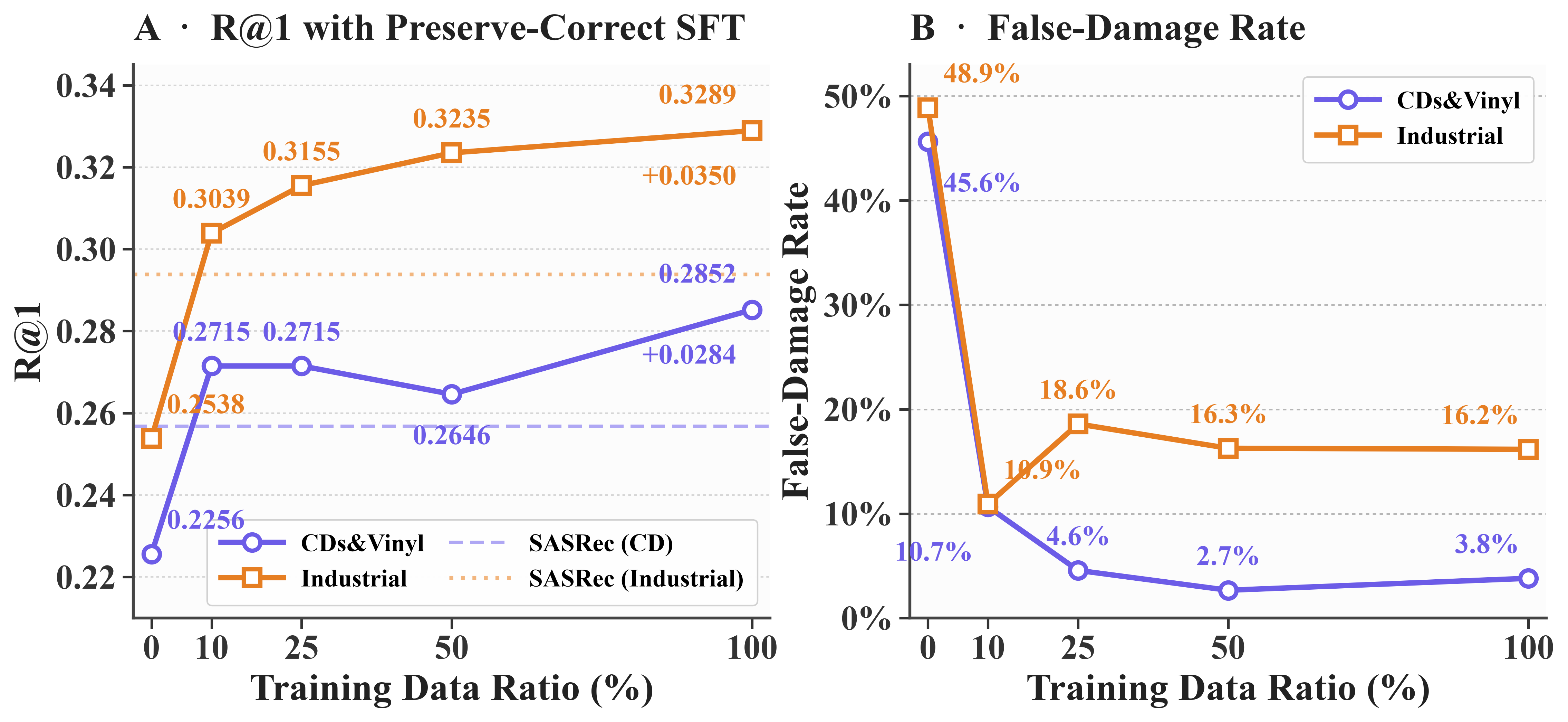}
\vspace{-1mm}
\caption{Experience-driven acquisition of recommendation decision competence under the real retrieved-list setting. Increasing the amount of experience-derived training data improves top-1 recommendation accuracy while substantially reducing harmful ranking interventions.}
\label{fig:rq5_scaling}
\vspace{-2mm}
\end{figure}

\noindent\textbf{Learning Decision Competence from Experience.} We investigate how recommendation decision competence evolves with increasing amounts of behavioral supervision, varying the training-data proportion from 0\% (prompt-only) to 100\% while retaining the same collaborative architecture and decision interface. As shown in Figure~\ref{fig:rq5_scaling}, the prompt-only variant underperforms SASRec on both CDs \& Vinyl and Industrial despite having access to structured preference knowledge and collaborative priors. With only 10\% of the experience-derived supervision, \textsc{AgentCR} already surpasses the source recommender on both datasets, while the full-data model achieves the highest R@1 among the evaluated training ratios. This contrast reveals that effective recommendation decision-making is not an automatic consequence of access to informative preference knowledge, but can be acquired by learning from behavioral experience.

\noindent\textbf{From Collaborative Reasoning to Reliable Decisions.} Beyond ranking accuracy, experience internalization substantially improves the reliability of agentic interventions. As reported in Table~\ref{tab:rq5_prompt_to_sft}, R@1 increases by 5.96 and 7.51 percentage points on CDs \& Vinyl and Industrial, respectively, while the corresponding false-damage rates decrease from 45.63\% to 3.80\% and from 48.89\% to 16.16\%. Consequently, net rescue changes from $-32$ to $+29$ and from $-135$ to $+118$, transforming initially detrimental interventions into beneficial decision refinement. These results suggest that an important aspect of acquired decision competence lies in regulating when to revise existing recommendations, rather than merely generating alternative rankings. Additional scaling and analyses are provided in Appendices~\ref{app:rq5_scaling}.

\subsection{RQ3: Behavioral Evolution of Decision Competence}
\label{subsec:rq3_behavioral_evolution}

\noindent\textbf{From Aggressive Revision to Selective Intervention.} To understand how experience internalization reshapes agentic decision-making, we decompose recommendation improvements into successful corrections (\textit{rescue}) and harmful revisions of correct source decisions (\textit{false damage}). The improvement in top-1 recommendation accuracy can be exactly expressed as
\begin{equation}
    \Delta\mathrm{R@1}
    =
    \frac{\mathrm{Rescue}-\mathrm{FalseDamage}}{N},
\end{equation}
where $N$ denotes the number of evaluated recall-hit users. As shown in Table~\ref{tab:rq4_preserve_rescue}, the learned policy achieves positive net improvements across all three evaluated datasets by balancing decision preservation and correction. More importantly, comparing the prompt-only and experience-trained variants reveals that improved decision competence does not necessarily arise from correcting more errors. On CDs \& Vinyl, successful corrections decrease from 88 to 39 after learning, while false damage decreases substantially from 120 to 10. A similar pattern emerges on Industrial, where successful corrections decrease from 349 to 278, but false damage decreases from 484 to 160. Further intervention analysis on CDs \& Vinyl reveals that the learned policy retains 90.2\% of the original top-1 decisions, with its remaining interventions yielding a net gain of 29 correct recommendations. These observations reveal that experience internalization improves decision competence primarily by regulating the benefits and risks of ranking interventions rather than simply increasing correction frequency. Detailed behavioral decompositions and intervention statistics are provided in Appendices~\ref{app:rq6_recoverability} and~\ref{app:selective_intervention}.

\begin{figure}[t]
\centering
\includegraphics[width=0.6\linewidth]{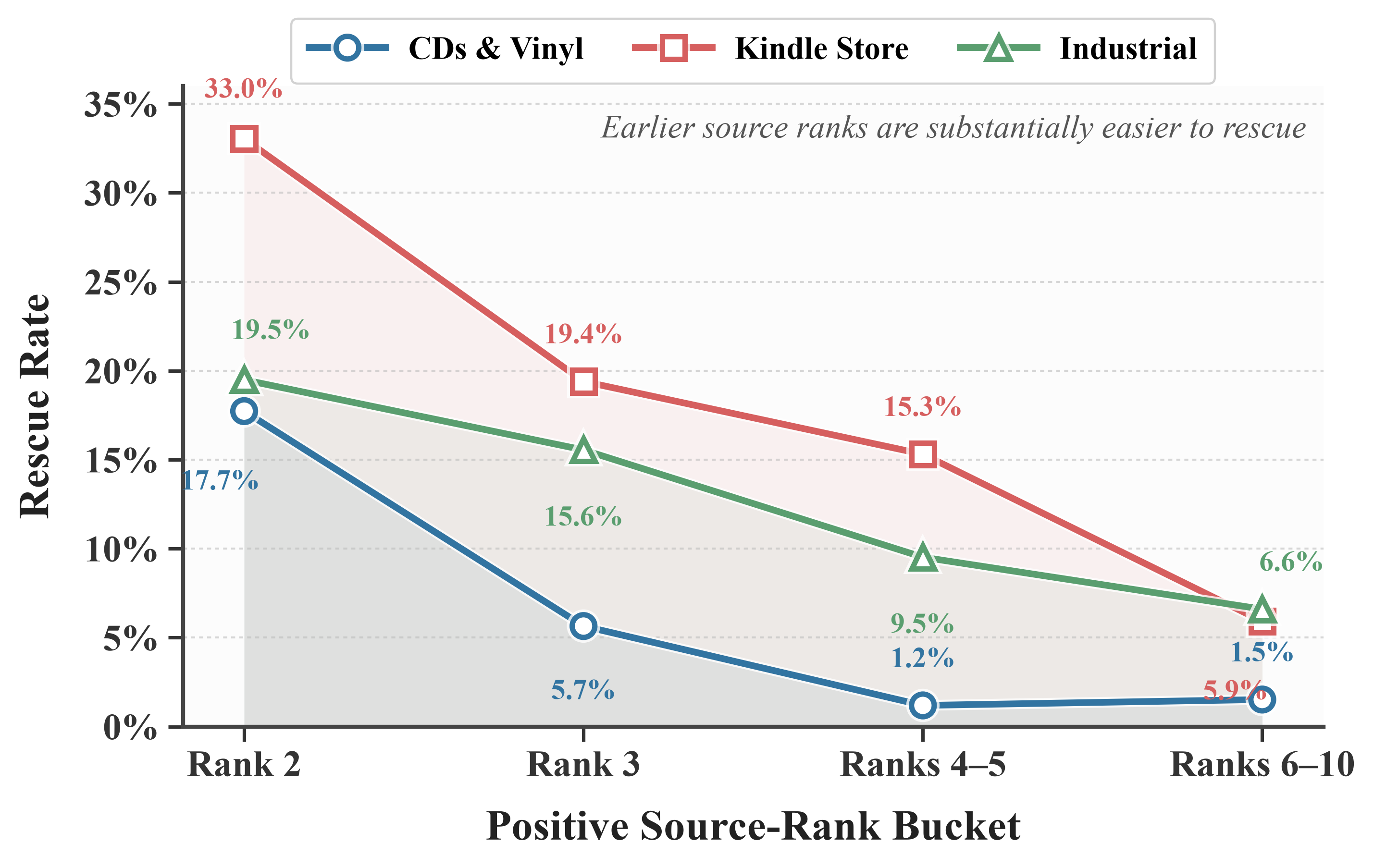}
\vspace{-1mm}
\caption{Recoverability of recommendation errors across different source-rank positions. The learned decision policy is more effective at correcting near-miss errors than recovering positive items ranked substantially lower in the source list.}
\label{fig:rq6_recoverability}
\vspace{-2mm}
\end{figure}

\noindent\textbf{Recoverability of Collaborative Ranking Errors.} Figure~\ref{fig:rq6_recoverability} further reveals that the effectiveness of decision correction is closely associated with the original collaborative ranking. Across CDs \& Vinyl, Kindle Store, and Industrial, positives originally ranked second or third account for 82.1\%, 66.7\%, and 59.4\% of all successful corrections, respectively. Their aggregated rescue rates are 7.95, 4.72, and 2.71 times those of positives at ranks 6--10, indicating that the learned policy is particularly effective at resolving near-miss recommendation errors. These findings suggest that the benefits of experience-driven decision learning depend partly on the quality of the available collaborative priors. Rather than indiscriminately restructuring candidate rankings, the learned policy achieves improvements primarily through preserving reliable source decisions and selectively recovering errors among highly ranked candidates.

\begin{table*}[t]
\centering
\scriptsize
\setlength{\tabcolsep}{4.0pt}
\renewcommand{\arraystretch}{1.10}
\caption{Behavioral decomposition of learned recommendation decision competence under the real retrieved-list setting. Preserve and false damage characterize the agent's behavior on source-correct instances, while rescue measures successful corrections on source-incorrect instances. Net rescue quantifies the overall benefit of agentic interventions.}
\label{tab:rq4_preserve_rescue}
\resizebox{\textwidth}{!}{%
\begin{tabular}{lcccccccccc}
\toprule
\textbf{Dataset} & \textbf{\#Users} & \multicolumn{3}{c}{\textbf{Decision Preservation}} & \multicolumn{2}{c}{\textbf{Decision Correction}} & \multicolumn{4}{c}{\textbf{Net Effect}} \\
\cmidrule(lr){3-5} \cmidrule(lr){6-7} \cmidrule(lr){8-11}
& & \textbf{Preserve} & \textbf{False Damage} & \textbf{FD Rate} & \textbf{Rescue} & \textbf{Rescue Rate} & \textbf{Net Rescue} & \textbf{Source R@1} & \textbf{AgentCR R@1} & \textbf{$\Delta$R@1} \\
\midrule
CDs\&Vinyl   & 1,024 & 253 / 263 & 10  & 3.80\%  & 39 / 761    & 5.12\%  & $\mathbf{+29}$  & 0.2568 & \textbf{0.2852} & $\mathbf{+0.0283}$ \\
Kindle Store & 669   & 213 / 223 & 10  & 4.48\%  & 75 / 446    & 16.82\% & $\mathbf{+65}$  & 0.3333 & \textbf{0.4305} & $\mathbf{+0.0972}$ \\
Industrial   & 3,369 & 830 / 990 & 160 & 16.16\% & 278 / 2,379 & 11.69\% & $\mathbf{+118}$ & 0.2939 & \textbf{0.3289} & $\mathbf{+0.0350}$ \\
\bottomrule
\end{tabular}%
}
\vspace{-2mm}
\end{table*}

\subsection{RQ4: Impact of Decision Evidence and Experience Representation}
\label{subsec:rq3_ablation}

\noindent\textbf{Impact of Collaborative Decision Evidence.} As shown in Table~\ref{tab:rq3_ablation}, removing explicit source-order information reduces R@1 from 0.2256 to 0.1816 on CDs \& Vinyl and from 0.2538 to 0.1906 on Industrial, with consistent degradation across the remaining metrics. These results demonstrate that collaborative priors provide valuable decision evidence complementary to personalized preference knowledge and item semantics. Nevertheless, access to such evidence alone remains insufficient for the prompt-only policy to outperform the source recommender. This observation reinforces the distinction between the availability of informative decision evidence and the competence required to utilize it effectively.

\noindent\textbf{Impact of Experience Representation.} We further examine how the representation of behavioral experience influences competence acquisition. Item-level relevance supervision does not improve top-1 accuracy over the prompt-only configuration, despite modest gains in deeper-ranking metrics. In contrast, listwise supervision with the observed item prioritized substantially improves R@1 on both datasets. However, the effectiveness of listwise learning also depends on how the remaining candidates are represented in the supervision targets. Compared with randomized-tail supervision, preserving the collaborative prior improves R@3 by 6.05 and 12.08 percentage points and N@5 by 3.02 and 7.00 percentage points on CDs \& Vinyl and Industrial, respectively, while maintaining comparable or better R@1. Additional controlled experiments in Appendix~\ref{app:learning_mechanism_analysis} further support the value of preserving informative ranking structure under incomplete behavioral feedback. These findings suggest that effective experience internalization depends not only on learning from observed outcomes but also on how these outcomes are represented in relation to existing decision knowledge.

\begin{table*}[t]
\centering
\scriptsize
\setlength{\tabcolsep}{3pt}
\caption{Impact of collaborative decision evidence and experience representation under the real retrieved-list setting. All configurations are evaluated on identical SASRec top-10 candidate lists and recall-hit users. Trainable configurations employ supervised fine-tuning with different experience-derived learning targets. Randomized-tail supervision prioritizes the observed item while randomizing the remaining candidates. The best results for each metric are highlighted in bold.}
\label{tab:rq3_ablation}
\resizebox{\textwidth}{!}{%
\begin{tabular}{lcl*{10}{c}}
\toprule
\textbf{Decision} & \textbf{Collaborative} & \textbf{Experience} & \multicolumn{5}{c}{\textbf{CDs \& Vinyl}} & \multicolumn{5}{c}{\textbf{Industrial}} \\
\cmidrule(lr){4-8} \cmidrule(lr){9-13}
\textbf{Configuration} & \textbf{Prior} & \textbf{Representation} & \textbf{R@1} & \textbf{R@3} & \textbf{R@5} & \textbf{N@3} & \textbf{N@5} & \textbf{R@1} & \textbf{R@3} & \textbf{R@5} & \textbf{N@3} & \textbf{N@5} \\
\midrule
\multicolumn{13}{l}{\textit{Source Reference}} \\
SASRec & -- & -- & 0.2568 & 0.5156 & 0.6797 & 0.4043 & 0.4722 & 0.2939 & 0.5675 & 0.7391 & 0.4520 & 0.5226 \\
\midrule
\multicolumn{13}{l}{\textit{Decision Evidence}} \\
Prompt-only w/o Source & No & None & 0.1816 & 0.4365 & 0.6289 & 0.3261 & 0.4047 & 0.1906 & 0.4533 & 0.6497 & 0.3406 & 0.4212 \\
Prompt-only & Yes & None & 0.2256 & 0.4844 & 0.6641 & 0.3734 & 0.4476 & 0.2538 & 0.5162 & 0.6854 & 0.4049 & 0.4746 \\
\midrule
\multicolumn{13}{l}{\textit{Experience Representation}} \\
Item-Level Learning & Yes & Item-level relevance & 0.2197 & 0.4922 & 0.6719 & 0.3751 & 0.4478 & 0.2467 & 0.5459 & 0.7361 & 0.4186 & 0.4969 \\
Listwise Learning & Yes & Randomized tail & \textbf{0.2881} & 0.4590 & 0.6250 & 0.3872 & 0.4554 & 0.3256 & 0.4687 & 0.6361 & 0.4068 & 0.4753 \\
\textsc{AgentCR} (Ours) & Yes & Prior-preserving listwise & 0.2852 & \textbf{0.5195} & \textbf{0.6846} & \textbf{0.4173} & \textbf{0.4856} & \textbf{0.3289} & \textbf{0.5895} & \textbf{0.7504} & \textbf{0.4794} & \textbf{0.5453} \\
\bottomrule
\end{tabular}%
}
\vspace{-2mm}
\end{table*}

\subsection{RQ5: Generality of Experience-Driven Competence Acquisition}
\label{subsec:rq7_robustness}

\noindent\textbf{Generality across LLM Backbones and Model Scales.} Tables~\ref{tab:cross_llm_real_retrieved_cd} and~\ref{tab:cross_llm_cf_hard_cd} examine the effectiveness of experience internalization across Qwen3-8B, Qwen3-14B, and Llama-3.1-8B-Instruct. Under the real retrieved-list setting, all three prompt-only variants underperform SASRec, including the larger Qwen3-14B model. Experience internalization improves their R@1 by 5.96, 5.28, and 9.08 percentage points, respectively, enabling all three backbones to surpass the original source ranking. Under the CF-hard setting, the trained variants achieve R@1 of 0.4063, 0.4569, and 0.4872, respectively. Notably, Llama-3.1-8B-Instruct exhibits the weakest initial recommendation performance under naturally retrieved candidates but achieves the strongest hard-negative discrimination after learning. These results demonstrate that effective recommendation decision competence can be acquired across heterogeneous LLM backbones and is not solely determined by their initial capabilities or parameter scales.

\noindent\textbf{Generality across Collaborative Priors.} We further examine the adaptability of experience-driven competence acquisition by replacing SASRec with GRU4Rec, introducing different retrieved candidates and collaborative ranking priors. As shown in Table~\ref{tab:source_swap_gru4rec}, experience internalization improves R@1 from 0.1878 to 0.2445, yielding absolute gains of 5.67 and 7.18 percentage points over the prompt-only variant and the original GRU4Rec ranking, respectively, with consistent improvements across the remaining metrics. These results support the effectiveness of the source-conditioned decision interface, which incorporates collaborative ranking knowledge without relying on model-specific scores or internal representations. More importantly, they demonstrate that the proposed experience learning framework can accommodate alternative sources of recommendation evidence rather than being restricted to the decision structure of a particular collaborative model. Complete experimental results are provided in Appendices~\ref{app:cross_llm_backbone} and~\ref{app:source_swap_gru4rec}.

\section{Conclusion}
\label{sec:conclusion}

In this work, we present \textsc{AgentCR}, a self-improving agentic recommendation framework that acquires decision competence through behavioral experience. By integrating collaborative experience generation, reflective experience retention, and parametric experience internalization, \textsc{AgentCR} enables recommendation agents to retain personalized preference knowledge and acquire reusable decision capabilities. Extensive experiments across public and industrial datasets demonstrate its effectiveness in both recommendation refinement and preference discrimination. Behavioral analyses further reveal that competence acquisition improves the selectivity and reliability of agentic decisions, while experiments across different LLM backbones and collaborative retrieval sources demonstrate the generality of the framework. These findings highlight a fundamental principle for agentic recommendation: effective decision-making requires not only accumulating preference knowledge but also learning how to translate such knowledge into reliable decisions. Our work provides a foundation for advancing agentic recommendation toward experience-driven self-improvement.

\bibliography{iclr2027_conference}
\bibliographystyle{iclr2027_conference}

\clearpage

\appendix
\section*{Appendix}

\section{Extended Related Work}
\label{app:related_work}

\subsection{LLM-Enhanced Recommender Systems}
\label{app:rw_llm_rec}

Large language models have recently emerged as an important direction in recommender systems~\cite{yu2024ra,yang2024sequential,lin2025order}, mainly because they provide a unified language interface for representing users, items, contexts, and recommendation tasks~\cite{li2024calrec,tsai2024leveraging,wang2024reinforcement}. A representative line of work formulates recommendation as language generation or instruction following, where user histories, item attributes, reviews, and task descriptions are converted into textual prompts or text-to-text prediction formats~\cite{kim2024driven,wang2025msl,lei2024recexplainer}. For example, P5~\cite{geng2022recommendation} and OpenP5~\cite{xu2024openp5} unify multiple recommendation tasks under a generative language modeling paradigm, while TALLRec~\cite{bao2023tallrec}, LLM4Rec~\cite{zhu2024collaborative}, LLaRA~\cite{liao2024llara}, RecGPT~\cite{jiang2025recgpt}, and related instruction-tuned recommenders explore how to adapt LLMs to rating prediction, sequential recommendation, direct recommendation, and explanation generation~\cite{gao2023chat}. Recent advances further extend this paradigm through hierarchical sequence representations, structured modeling of lifelong user behaviors, and latent reasoning for generative recommendation~\cite{zhao2025hierarchical,xia2025hierarchical,xia2026larec}. These studies show that language models can serve not only as text encoders but also as task-level recommendation models capable of following instructions and reasoning over complex behavioral information.

Another line of work uses LLMs or pretrained language models to enhance conventional recommender architectures with semantic representations~\cite{liu2025improving}. Text-enhanced sequential recommenders such as UniSRec~\cite{hou2022towards}, RecFormer~\cite{li2023text}, VQ-Rec~\cite{hou2023learning}, TASTE~\cite{liu2023text}, TedRec~\cite{xu2024sequence}, and CCFRec~\cite{liu2025bridging} exploit item descriptions, semantic IDs, textual matching signals, or pretrained text encoders to improve user--item modeling. Graph-based and representation-learning methods such as LLMRec~\cite{wei2024llmrec}, RLMRec~\cite{ren2024representation}, and KAR~\cite{xi2024towards} further use LLM-generated profiles, semantic augmentations, knowledge descriptions, or cross-view alignment objectives to enrich collaborative filtering models. Complementary advances in LLM-based ranking also demonstrate the potential of comparative reasoning mechanisms for determining relative preferences among competing candidates~\cite{chen2025tourrank}. Together, these developments broaden the information sources and reasoning capabilities available to recommendation models, while motivating further investigation into how such capabilities can be translated into effective ranking decisions.

\subsection{Multi-Agent LLMs for Recommendation}
\label{app:rw_agentic_rec}

Beyond using LLMs as encoders or generators, recent work has begun to formulate recommendation as an agentic process~\cite{wang2024recmind,huang2025towards,maragheh2025future,liu2026recoworld}. Interactive recommender agents such as InteRecAgent~\cite{huang2025recommender}, RecAgent~\cite{wang2023recagent}, Agent4Rec~\cite{zhang2024generative}, Chat-Rec~\cite{gao2023chat}, and related conversational or tool-augmented systems integrate LLM agents with user interaction, task planning, memory, and external recommendation tools. Recent studies further explore reasoning and reflective refinement, iterative feedback-driven preference alignment, and the integration of heterogeneous recommendation evidence~\cite{gu2025r,xia2025trackrec,yang2026agent}. These methods represent an important step toward more flexible recommendation systems in which agents actively interpret behavioral information and participate in recommendation decisions rather than merely generating auxiliary semantic representations.

Multi-agent collaboration provides a natural architectural foundation for coordinating heterogeneous reasoning and decision-making capabilities~\cite{yang2025learning,yang2025maestro}. Within recommender systems, AgentCF~\cite{zhang2024agentcf} models users and items as autonomous language agents and studies collaborative learning through agent interactions, while MACRec~\cite{wang2024macrec} organizes recommendation with multiple specialized agents responsible for task interpretation, analysis, reflection, and information retrieval. Beyond prompt-based coordination, recent research has increasingly explored feedback-driven optimization of agentic recommendation policies~\cite{li2026agenticrec}. This direction is also closely related to broader advances in learnable agentic collaboration, where behavioral feedback, outcome-aligned optimization, and co-training provide mechanisms for improving complementary agent capabilities~\cite{yang2026adaptive,zhang2026oases,yang2026synco}. These developments motivate a transition from static multi-agent coordination toward experience-driven collaborative decision-making.

Memory and reflection constitute another important dimension of agentic recommendation. Memory-oriented recommenders, including MemRec~\cite{chen2026memrec}, A-MemRec~\cite{nguyen2026amem4rec}, and related memory-augmented frameworks, investigate how semantic memory, belief states, collaborative memory graphs, and reflection-based updates can support long-term personalization. More broadly, recent studies on LLM agents have examined contextual memory reinstatement, memory retrieval under changing preferences, and the retention of reasoning knowledge within collaborative inference processes~\cite{yang2026ramem,qin2026memory,ping2026rem}. Emerging research further emphasizes that retrieving relevant memories does not necessarily provide sufficient evidence for effective downstream decisions~\cite{li2026relevant}. These observations motivate a distinction between the knowledge available to an agent and its ability to utilize such knowledge effectively. Complementing existing research on agentic collaboration, memory, and feedback-driven learning, \textsc{AgentCR} investigates how recommendation experiences can be retained as personalized knowledge and internalized as reusable decision competence through a unified experience-driven learning framework.

\section{Method}
\label{app:method}

\subsection{Problem Formulation}
\label{app:problem_formulation}

In this section, we provide a comprehensive formulation 
of experience-driven agentic recommendation. Rather than 
viewing recommendation solely as a ranking problem, we 
formulate it as a learning process in which accumulated 
behavioral experience enables an agentic system to refine 
its preference knowledge and acquire more effective 
decision competence.

\subsubsection{Agentic Recommendation Decision-Making}

Let $\mathcal{U}$ and $\mathcal{I}$ denote the user set 
and the item corpus, respectively. For each user 
$u \in \mathcal{U}$, we denote the chronological interaction 
history available before step $t$ as
\begin{equation}
    H_{u,t} = (i_{u,1}, i_{u,2}, \ldots, i_{u,t-1}),
\end{equation}
where $i_{u,j} \in \mathcal{I}$ represents an observed 
historical interaction. We further denote the accumulated 
reflective memory available at step $t$ as 
$\mathcal{M}_{u,t}$, which contains experience-derived 
preference knowledge and decision guidance.

We characterize an agentic recommender as
$\mathcal{A}_{\theta,\mathcal{M}}$, where $\theta$ denotes 
the parameters of its decision policy and $\mathcal{M}$ 
represents the collection of explicit memory states 
maintained by the system. Its recommendation process 
involves two conceptually distinct components.

\noindent\textbf{Preference Cognition.}
The agent constructs a structured preference state from 
historical interactions and accumulated memory:
\begin{equation}
    s_{u,t} = \Phi(H_{u,t}, \mathcal{M}_{u,t}),
    \label{eq:preference_cognition}
\end{equation}
where $\Phi$ denotes the preference-state construction 
mechanism. The resulting state represents the agent's 
current understanding of the user, including stable 
preferences, emerging interests, and experience-derived 
guidance.

\noindent\textbf{Recommendation Decision.}
Given a source recommender, let
\begin{equation}
    C_{u,t} = (c_{u,t}^{1}, c_{u,t}^{2}, \ldots, 
    c_{u,t}^{K})
\end{equation}
denote its ordered candidate list, where the ordering 
provides an informative yet imperfect collaborative prior. 
Let $X_{u,t}$ denote the associated item metadata. The 
agentic decision policy produces a complete ranking:
\begin{equation}
    \pi_{u,t} = f_{\theta}(s_{u,t}, C_{u,t}, X_{u,t}),
    \quad \pi_{u,t} \in \operatorname{Perm}(C_{u,t}),
    \label{eq:recommendation_decision}
\end{equation}
where $\operatorname{Perm}(C_{u,t})$ denotes the set of 
valid permutations of the candidate list.

Under this formulation, \textit{decision competence} 
characterizes the ability of the policy $f_{\theta}$ to 
translate available preference knowledge and heterogeneous 
recommendation evidence into effective ranking decisions. 
It is conceptually distinct from preference cognition: 
a more informative preference state does not necessarily 
guarantee a more effective decision policy.

\subsubsection{Recommendation Experience}

We denote the subsequent observed interaction of user $u$ 
at step $t$ as $y_{u,t} \in \mathcal{I}$. Once this 
behavioral outcome becomes available, we define a 
recommendation experience as
\begin{equation}
    e_{u,t} =
    \underbrace{
        (s_{u,t}, C_{u,t}, X_{u,t})
    }_{\text{Decision Context}}
    \oplus
    \underbrace{
        (\pi_{u,t}, y_{u,t})
    }_{\text{Decision and Outcome}},
    \label{eq:recommendation_experience}
\end{equation}
where $\oplus$ denotes tuple concatenation. A collection 
of recommendation experiences is represented as
\begin{equation}
    \mathcal{E} =
    \{e_{u,t} \mid (u,t) \in \mathcal{D}_{\mathrm{train}}\},
\end{equation}
where $\mathcal{D}_{\mathrm{train}}$ denotes the set of 
training interactions.

Unlike raw interaction histories, recommendation 
experiences explicitly associate the agent's available 
knowledge and decision context with its generated decision 
and the subsequently observed behavioral outcome. Such 
experiences therefore provide both evidence for refining 
personalized preference knowledge and supervision for 
improving recommendation decision-making.

Nevertheless, behavioral experience provides inherently 
incomplete supervision. An observed interaction identifies 
a positive item but neither specifies a complete preference 
ordering over unobserved candidates nor verifies the 
agent's underlying reasoning. Moreover, when 
$y_{u,t} \notin C_{u,t}$, the observed item cannot be 
recovered by reranking alone. These properties distinguish 
experience-driven recommendation learning from learning 
with fully specified decision targets.

In this work, recommendation experiences are constructed 
through offline behavioral replay, where agent-generated 
decisions are evaluated against chronologically observed 
historical interactions. The logged outcomes are not assumed 
to be causally induced by the agent's recommendations. 
All decision contexts are constructed exclusively from 
information available before the corresponding interaction.

\subsubsection{Experience-Driven Agentic Self-Improvement}

Given an initial agentic recommender 
$\mathcal{A}_{\theta,\mathcal{M}}$ and accumulated 
recommendation experiences $\mathcal{E}$, we formulate 
self-improvement as a transformation
\begin{equation}
    \mathcal{A}_{\theta,\mathcal{M}}
    \xrightarrow{\;\mathcal{E}\;}
    \mathcal{A}_{\theta^{\star},\mathcal{M}^{\star}},
    \label{eq:agentic_self_improvement}
\end{equation}
where $\mathcal{M}^{\star}$ represents the resulting 
experience-refined memory states and $\theta^{\star}$ 
denotes the learned decision policy.

This transformation encompasses two complementary forms 
of experience utilization.

\noindent\textbf{Experience Retention.}
The system abstracts recommendation experiences into 
reusable preference knowledge and reflective guidance, 
incrementally refining its explicit memory:
\begin{equation}
    \mathcal{M}_{u,t+1}
    = \mathcal{R}(\mathcal{M}_{u,t}, e_{u,t}),
    \label{eq:experience_retention}
\end{equation}
where $\mathcal{R}$ denotes an experience retention 
operator. This process allows the system to adapt its 
preference cognition without requiring immediate parameter 
updates.

\noindent\textbf{Experience Internalization.}
Beyond retaining experience as explicit knowledge, the 
system exploits accumulated behavioral experiences to 
acquire reusable decision competence:
\begin{equation}
    \theta^{\star}
    = \mathcal{L}(\theta, \mathcal{E}),
    \label{eq:experience_internalization}
\end{equation}
where $\mathcal{L}$ denotes an experience-driven learning 
operator that transforms behavioral experience into 
parameterized decision capabilities. Unlike user-specific 
memory refinement, the resulting decision policy is shared 
across users.

\noindent\textbf{Self-Improvement Objective.}
Let $\mathcal{D}_{\mathrm{eval}}$ denote a held-out 
evaluation set and let $U(\pi_{u,t}, y_{u,t})$ denote 
a recommendation utility function that measures the 
effectiveness of a ranking decision with respect to the 
observed interaction. The expected utility of an agentic 
recommender is defined as
\begin{equation}
    \mathcal{J}(\mathcal{A}_{\theta,\mathcal{M}})
    =
    \mathbb{E}_{(u,t)\sim\mathcal{D}_{\mathrm{eval}}}
    \left[U(\pi_{u,t}, y_{u,t})\right].
\end{equation}

The objective of experience-driven self-improvement is 
to obtain an updated agentic recommender such that
\begin{equation}
    \mathcal{J}(
        \mathcal{A}_{\theta^{\star},\mathcal{M}^{\star}}
    )
    >
    \mathcal{J}(
        \mathcal{A}_{\theta,\mathcal{M}}
    ).
    \label{eq:self_improvement_objective}
\end{equation}

In our empirical setting, recommendation utility is 
measured through ranking metrics such as Recall@$k$ 
and NDCG@$k$ under fixed-candidate evaluation protocols. 
The above formulation characterizes the desired 
improvement in held-out recommendation effectiveness, 
rather than prescribing a particular optimization 
algorithm or guaranteeing monotonic improvement after 
each experience update.

Ultimately, this formulation emphasizes that agentic 
self-improvement involves not only refining what the 
system knows about users, but also improving its competence 
in acting upon that knowledge.

\subsection{Collaborative Experience Generation}
\label{app:experience_generation}

\noindent\textbf{Structured Preference Cognition.} As introduced in Section~\ref{sec:experience_generation}, the Memory Agent consolidates historical interactions $H_{u,t}$, optional user profiles $P_u$, and accumulated reflective memory $\mathcal{M}_{u,t}$ into a structured preference state:
\begin{equation}
    s_{u,t}=(m_{u,t},q_{u,t},z_{u,t}),
    \label{eq:structured_preference_state}
\end{equation}
where $m_{u,t}$ captures relatively persistent preference knowledge, $q_{u,t}$ represents recent interests and short-term intentions, and $z_{u,t}$ contains guidance retained from previous recommendation experiences. The long-term preference component further organizes positive preference patterns, negative or low-confidence preferences, and behavior-supported ranking guidance as $m_{u,t}=(p_{u,t},n_{u,t},b_{u,t})$. This structured representation allows the Memory Agent to consolidate heterogeneous behavioral evidence and incorporate previously retained knowledge into subsequent recommendation contexts.

\noindent\textbf{Source-Conditioned Listwise Decision-Making.} Given a source-ordered candidate list $C_{u,t}=(c_{u,t}^{1},\ldots,c_{u,t}^{K})$, the source-rank mapping is defined as $\rho_{u,t}(c_{u,t}^{j})=j$. Following Eq.~\eqref{eq:decision_context}, the Rank Agent receives a serialized context integrating the structured preference state, candidate metadata $X_{u,t}$, and explicit source-rank information. These components provide complementary personalized, semantic, and collaborative evidence for recommendation decisions. The source ranking is incorporated as contextual information without requiring access to numerical source scores or internal model representations.

The Rank Agent compares candidates within the shared decision context and generates a complete ranking permutation $\pi_{u,t}\in\operatorname{Perm}(C_{u,t})$. The output is represented as a machine-parseable ranking sequence containing each candidate exactly once. This decision format is maintained throughout collaborative inference and parametric learning, without requiring supervision over auxiliary natural-language reasoning. Detailed agent prompts are provided in Appendix~\ref{app:agent_prompts}.

\noindent\textbf{Behavior-Grounded Experience Construction.} Recommendation experiences are constructed through chronological replay of logged user interactions. At each step, the Memory Agent constructs the preference state and the Rank Agent generates a recommendation decision using the available decision context. The observed interaction $y_{u,t}$ is subsequently associated with the generated decision to form the structured experience defined in Eq.~\eqref{eq:experience_construction}. The resulting experience collection is expressed as
\begin{equation}
    \mathcal{E}
    =
    \bigcup_{u\in\mathcal{U}}
    \left\{
        e_{u,t}\mid t\in\mathcal{T}_u
    \right\},
    \label{eq:collaborative_experience_collection}
\end{equation}
where $\mathcal{T}_u$ denotes the eligible replay steps for user $u$. The current behavioral outcome is not identified to the decision-making agents, and knowledge derived from an experience is incorporated into subsequent preference states. In the CF-hard setting, the positive item is included during candidate construction without revealing its identity as the observed outcome to the agents. The accumulated experiences provide a common basis for reflective experience retention and parametric experience internalization.

\subsection{Reflective Experience Retention}
\label{app:experience_retention}

\noindent\textbf{Behavior-Grounded Reflection.} As introduced in Section~\ref{sec:experience_retention}, the Reflection Agent examines recommendation experiences by relating the available preference knowledge and candidate evidence to the generated ranking and observed behavioral outcome. The diagnostic process can be expressed as
\begin{equation}
    \ell_{u,t}
    =
    \operatorname{Diagnose}
    (s_{u,t},C_{u,t},X_{u,t},\pi_{u,t},y_{u,t}),
    \label{eq:listwise_diagnosis}
\end{equation}
which considers the effectiveness of the generated ranking relative to the original collaborative ranking and the observed interaction. Based on this analysis, the Reflection Agent identifies potential discrepancies between existing preference knowledge and recommendation decisions, such as insufficient consideration of recent interests or inappropriate reliance on particular recommendation evidence. These interpretations serve as behavior-grounded hypotheses for preference refinement rather than verified causal explanations of recommendation outcomes.

\noindent\textbf{Knowledge Abstraction and Retention.} Following Eq.~\eqref{eq:knowledge_abstraction}, the Reflection Agent abstracts instance-specific observations into reusable guidance concerning user preferences, contextual intentions, and the utilization of recommendation evidence. Rather than retaining complete reflection trajectories, the agent expresses the extracted knowledge as structured memory update operations:
\begin{equation}
    o_{u,t}
    =
    \operatorname{PlanUpdate}(s_{u,t},g_{u,t}),
    \label{eq:memory_update_operations}
\end{equation}
which describe additions or modifications to existing preference memory. A deterministic Memory Updater applies these operations following Eq.~\eqref{eq:reflective_memory_update}, consolidating newly acquired knowledge through filtering, merging, and deduplication. This design separates the semantic interpretation of recommendation experiences from their persistent incorporation into memory. The diagnostic analysis, knowledge abstraction, and update planning are functional components of a single Reflection Agent rather than independently optimized modules.

\noindent\textbf{Chronological Memory Evolution.} Reflective memory evolves through successive recommendation experiences:
\begin{equation}
    \mathcal{M}_{u,1}
    \xrightarrow{e_{u,1}}
    \mathcal{M}_{u,2}
    \xrightarrow{e_{u,2}}
    \cdots
    \xrightarrow{e_{u,T_u}}
    \mathcal{M}_{u,T_u+1}.
    \label{eq:memory_evolution}
\end{equation}
At each subsequent interaction step, the Memory Agent incorporates the updated memory into preference-state construction:
\begin{equation}
    s_{u,t+1}
    =
    \operatorname{Memory}
    (H_{u,t+1},P_u,\mathcal{M}_{u,t+1}).
    \label{eq:experience_refined_cognition}
\end{equation}
The chronological replay process ensures that guidance derived from the current behavioral outcome is incorporated into subsequent preference states rather than the decision context associated with that outcome. Throughout this process, the parameters of the Memory Agent and Reflection Agent remain unchanged, allowing personalized experiential knowledge to evolve through non-parametric memory updates. Detailed agent prompts are provided in Appendix~\ref{app:agent_prompts}.

\subsection{Parametric Experience Internalization}
\label{app:experience_internalization}

\noindent\textbf{Behavior-Grounded Supervision Construction.} As introduced in Section~\ref{sec:experience_internalization}, \textsc{AgentCR} constructs decision-level supervision from observed behavioral outcomes while retaining the original collaborative ranking as a structural prior. Given an experience $e_{u,t}$, the supervision target depends on the source ranking $C_{u,t}$ and the observed positive item $y_{u,t}$ rather than directly imitating the agent-generated ranking or reflective explanations. For experiences satisfying $y_{u,t}\in C_{u,t}$, the target construction follows Eq.~\eqref{eq:prior_preserving_target}:
\begin{equation}
    \widetilde{\pi}_{u,t}
    =
    (y_{u,t})\oplus C_{u,t}^{\setminus y_{u,t}},
\end{equation}
where the observed item is placed first and the relative ordering of all remaining candidates is preserved.

This construction corresponds to the minimum-distance objective in Eq.~\eqref{eq:prior_preserving_objective}. Specifically, promoting the observed item from source position $\rho_{u,t}(y_{u,t})$ to the first position necessarily reverses its ordering relative to the preceding candidates. Preserving all other ordering relations achieves the minimum Kendall distance. Consequently, the construction retains the original ranking when its top-ranked item agrees with the observed outcome and otherwise introduces a minimal correction. The retained ordering among unobserved candidates is treated as a collaborative prior rather than verified behavioral supervision.

\noindent\textbf{Experience-Derived Training and Optimization.} Parametric learning operates on experiences whose observed positive items are contained within the corresponding candidate lists. For each eligible experience, the original decision context $x_{u,t}$ is retained as the training input, while the constructed ranking is converted into a machine-parseable target sequence $\widetilde{a}_{u,t}=\operatorname{Format}(\widetilde{\pi}_{u,t})$. The resulting supervision dataset follows Eq.~\eqref{eq:internalization_dataset}. Experiences with unavailable positive items are excluded because their behavioral outcomes cannot be recovered through candidate reranking.

The Rank Agent is optimized using the autoregressive learning objective in Eq.~\eqref{eq:internalization_loss}:
\begin{equation}
    \theta^{\star}
    =
    \arg\min_{\theta}
    \mathcal{L}_{\mathrm{int}}(\theta).
    \label{eq:competence_optimization}
\end{equation}
In practice, we employ LoRA-based supervised fine-tuning, updating only the adaptation parameters of the Rank Agent while keeping its backbone weights frozen. Supervision is applied directly to ranking targets without requiring the reproduction of natural-language reasoning or reflective explanations. Detailed training configurations are provided in Appendix~\ref{app:sft_settings}.

\noindent\textbf{Integration of Learned Decision Competence.} Following chronological experience collection and reflective memory updates, the Rank Agent is optimized over the accumulated supervision dataset and subsequently reintegrated into the original collaborative architecture. The resulting decision process is
\begin{equation}
    \pi_{u,t}^{\star}
    =
    \operatorname{Rank}_{\theta^{\star}}
    \left(
        \operatorname{Serialize}
        (s_{u,t},C_{u,t},\rho_{u,t},X_{u,t})
    \right).
    \label{eq:reintegrated_decision_policy}
\end{equation}
The remaining components retain their original functions and parameters or update rules. The decision interface remains consistent between training and inference, without exposing the current behavioral outcome to the decision-making agents. Reflective experience retention therefore supports the evolution of personalized knowledge, while parametric experience internalization enables the shared ranking policy to learn from behavioral experiences across users and recommendation contexts.

\section{Experiments}
\label{app:exp}

In this section, we provide supplementary experimental details and extended analyses of \textsc{AgentCR}. We first present the experimental setup, including datasets, evaluation protocols, baseline implementations, and training configurations, followed by the prompt templates of the core agents. We further report additional experiments and diagnostic analyses to provide deeper insights into experience-driven competence acquisition, behavioral evolution, learning mechanisms, and the generality of the proposed framework.

\subsection{Experimental Setup}
\label{app:experimental_setup}

\subsubsection{Datasets and Evaluation Protocol}
\label{app:datasets}
\label{app:data_splitting}
\label{app:candidate_construction}
\label{app:evaluation_protocol}

\noindent\textbf{Datasets and Data Splitting.} We evaluate \textsc{AgentCR} on three public Amazon review datasets\footnote{\url{http://jmcauley.ucsd.edu/data/amazon/}} (CDs \& Vinyl, Kindle Store, and Grocery and Gourmet Food) and an anonymized industrial recommendation dataset. We apply a $k$-core-style filtering strategy, retaining users with at least ten interactions and removing extremely sparse items. For the public datasets, users are sampled with a fixed seed when necessary. All methods follow a chronological leave-one-out protocol, using the last interaction for testing, the second last for validation, and earlier interactions for training. Ranking contexts contain at least five historical interactions and are truncated to the most recent twenty items. Reflective memory is updated chronologically during behavioral replay, while parametric supervision is constructed from training experiences. Dataset statistics and evaluation populations are reported in Table~\ref{tab:dataset_statistics}.

\begin{table*}[t]
\centering
\small
\setlength{\tabcolsep}{5pt}
\begin{tabular}{lrrrrrr}
\toprule
\textbf{Dataset} & \textbf{\#Users} & \textbf{\#Items} & \textbf{\#Inter.} & \textbf{Avg. Inter./U} & \textbf{Density} & \textbf{Retrieved Hits} \\
\midrule
CDs \& Vinyl & 9,198 & 8,669 & 183,878 & 19.99 & 0.2306\% & 1,024 \\
Kindle Store & 15,000 & 95,410 & 352,946 & 23.53 & 0.0247\% & 669 \\
Grocery & 15,000 & 17,829 & 277,423 & 18.49 & 0.1037\% & 413 \\
Industrial & 18,151 & 14,230 & 471,594 & 25.98 & 0.1826\% & 3,369 \\
\bottomrule
\end{tabular}
\caption{Dataset statistics and evaluation populations. Retrieved Hits denotes the number of recall-hit users in the real retrieved-list setting. The CF-hard setting includes all listed users. Both settings contain ten candidates per instance. Density is the number of interactions divided by the product of the numbers of users and items.}
\label{tab:dataset_statistics}
\label{tab:candidate_statistics}
\end{table*}

\noindent\textbf{Candidate Construction.} We adopt two fixed-candidate reranking protocols, with SASRec as the default collaborative source. In the real retrieved-list setting, candidates are the original top-10 items retrieved from the full item corpus, and evaluation is restricted to users whose held-out positive item is present in the list. This measures reranking effectiveness conditional on successful retrieval. In the CF-hard setting, each candidate list contains the held-out positive item and nine high-scoring SASRec hard negatives, allowing evaluation over all test users. Within each setting, all methods rank the same candidate items. For LLM-based methods, item cards are deterministically shuffled by sample ID, and explicit source ranks are provided when required by the method. The positive item is not identified to the agents as the ground-truth outcome during decision-making, including in the CF-hard setting where it is included by construction.

\noindent\textbf{Evaluation Metrics.} We report Recall@$k$ and NDCG@$k$ for $k\in\{1,3,5\}$, with MRR where applicable. Metrics are averaged over the corresponding evaluation population. For LLM-generated rankings, we remove duplicate or invalid identifiers and append missing candidates in source order; if the ranking cannot be recovered, the source order is used as the fallback. Source-relative behavioral metrics are defined in the corresponding experimental analyses.

\subsubsection{Baselines and Implementation Alignment}
\label{app:baselines}
\label{app:baseline_alignment}

\noindent\textbf{Compared Methods.} We compare \textsc{AgentCR} against fourteen representative baselines spanning four categories: (1) collaborative and sequential recommendation (BPR, LightGCN, NeuMF, GRU4Rec, BERT4Rec, and SASRec); (2) text-enhanced recommendation (VQ-Rec and TASTE); (3) LLM-based recommendation (P5, LLM4Rec, RLMRec, and LLMRec); and (4) agentic recommendation (MACRec and AgentCF). We additionally evaluate \textsc{AgentCR}$_{\mathrm{prompt}}$ without task-specific Rank Agent fine-tuning and \textsc{AgentCR}$_{\mathrm{SFT}}$ with experience-derived decision supervision. Their comparison assesses parametric experience internalization within the collaborative architecture, rather than independently isolating the contribution of reflective memory.

\noindent\textbf{Implementation Alignment.} All methods share the same user splits and candidate sets, with score ties resolved using the source order. Method-native language backbones and encoders are retained when integral to the original architecture, while unavailable proprietary features or APIs are replaced with local text representations where applicable. Industrial item texts are anonymized and may contain non-English content; no external translation or proprietary API-based feature generation is used. MACRec and AgentCF are adapted to the fixed-candidate protocol using Qwen3-8B and deterministic decoding. MACRec-adapted performs collaborative task analysis, reflection, and listwise ranking, while AgentCF-adapted constructs user and item profiles from training data and reasons over user--item compatibility through agent interaction and reflection. Both use training-history-based user information and candidate metadata without access to ground-truth labels, numerical source scores, or \textsc{AgentCR}-specific intermediate outputs. The same deterministic ranking repair procedure is applied to their outputs.

\subsubsection{Model and Training Configuration}
\label{app:llm_backbones}
\label{app:agentr_implementation}
\label{app:sft_settings}

\noindent\textbf{Agent Implementation.} Unless otherwise specified, all three agents use Qwen3-8B~\cite{yang2025qwen3}. We additionally evaluate Qwen3-14B and Llama-3.1-8B-Instruct~\cite{grattafiori2024llama} to investigate generality across model scales and backbone families. Offline replay and inference are implemented using vLLM with temperature zero. The maximum inference context length is 12,288 tokens, and item content is truncated to 160 characters. Although ranking contexts contain at most twenty historical interactions, memory construction can utilize longer available histories. Normalized agent prompts are provided in Appendix~\ref{app:agent_prompts}.

\noindent\textbf{Parametric Experience Internalization.} The Rank Agent is optimized using LoRA-based supervised fine-tuning with the prior-preserving ranking targets described in Section~\ref{sec:experience_internalization}. In the real retrieved-list setting, experiences without the observed item in the candidate list are excluded from parametric training. In CF-hard training, the positive item is included by construction and promoted to the first position while preserving the remaining order used for target construction. The original decision context is retained as input, and supervision is applied to the ranking output rather than free-form reasoning or reflective explanations. The Memory Agent and Reflection Agent remain frozen, and the deterministic Memory Updater is unchanged. Table~\ref{tab:sft_hyperparameters} summarizes the default implementation and training configuration.

\begin{table}[t]
\centering
\small
\begin{tabular}{ll}
\toprule
\textbf{Configuration} & \textbf{Value} \\
\midrule
\multicolumn{2}{l}{\textit{Inference and Data Processing}} \\
Default backbone & Qwen3-8B \\
Inference engine / temperature & vLLM / 0 \\
Maximum inference length & 12,288 tokens \\
Maximum item content length & 160 characters \\
Ranking history length & 5--20 interactions \\
Candidate size & 10 \\
Random seed & 42 \\
\midrule
\multicolumn{2}{l}{\textit{Rank Agent Fine-Tuning}} \\
Training method & LoRA SFT \\
LoRA rank / alpha / dropout & 16 / 32 / 0.05 \\
Target modules & Attention and MLP projections \\
Epochs & 1 \\
Per-device batch / accumulation & 1 / 2 \\
Effective batch size & 32 \\
Maximum training length & 6,144 tokens \\
Learning rate & $1\times10^{-4}$ \\
Optimizer / weight decay & AdamW / 0.01 \\
Scheduler / warmup ratio & Cosine / 0.03 \\
Precision & bfloat16 \\
Validation ratio & 0.02 \\
\bottomrule
\end{tabular}
\caption{Default implementation settings and Rank Agent fine-tuning hyperparameters.}
\label{tab:agentr_implementation}
\label{tab:sft_hyperparameters}
\end{table}


\lstdefinestyle{promptstyle}{
  basicstyle=\ttfamily\scriptsize,
  breaklines=true,
  columns=fullflexible,
  keepspaces=true,
  showstringspaces=false,
  frame=none
}

\newtcolorbox{agentpromptbox}[2][]{
  enhanced,
  breakable,
  colback=gray!3,
  colframe=gray!60,
  coltitle=black,
  fonttitle=\bfseries,
  fontupper=\small,
  title={#2},
  boxrule=0.5pt,
  arc=1mm,
  left=1.2mm,
  right=1.2mm,
  top=1mm,
  bottom=1mm,
  before skip=1.2mm,
  after skip=1.2mm,
  #1
}

\subsection{Prompt Templates for \textsc{AgentCR}}
\label{app:agent_prompts}

This section presents the normalized prompt templates of the core agents in \textsc{AgentCR}, including the Memory Agent, the Source-Conditioned Rank Agent, and the Reflection Agent. The templates retain the input structures, output schemas, and core instructions used in the implementation, with minor simplifications for readability. The source-conditioned ranking template corresponds to the real retrieved-list recommendation-refinement setting.

\begin{agentpromptbox}{Memory Agent Prompt}

\textbf{Role.}
The Memory Agent constructs a structured preference state from profile fields, semantic persona, interaction history, previous memory, and reflection memory. Behavioral history is treated as stronger evidence than demographic or persona text.

\textbf{System prompt.}
\begin{lstlisting}[style=promptstyle]
You are a user preference modeling expert for a recommendation system.
Build a structured user memory from profile fields, semantic persona, interaction
history item cards, previous memory, and reflection memory.
Behavior history is stronger evidence than demographic/persona text; do not treat
demographic labels as primary preference signals unless behavior supports them.
Output valid JSON only.
\end{lstlisting}

\textbf{User prompt structure.}
\begin{lstlisting}[style=promptstyle]
Construct structured user memory.

[user_id] {user_id}
[structured_profile_fields] {profile JSON, or "(profile disabled or empty)"}
[semantic_persona] {persona text, may be noisy}
[full_history_item_cards] {older -> newer item cards}
[recent_window_for_short_term] {recent item cards}
[previous_memory] {optional previous memory}
[reflection_memory] {optional accumulated reflection guidance}

Output JSON with EXACTLY this schema:
{
  "user_id": "...",
  "long_term_memory": {
    "stable_preferences": [
      {
        "content": "...",
        "source": "profile|history|llm_output|reflection",
        "confidence": "low|medium|high",
        "evidence": ["..."]
      }
    ],
    "profile_hypotheses": [
      {
        "content": "...",
        "source": "profile|llm_output",
        "confidence": "low|medium|high",
        "evidence": ["..."]
      }
    ],
    "negative_preferences": [
      {
        "content": "...",
        "source": "history|reflection|rule",
        "confidence": "low|medium|high"
      }
    ],
    "risk_rules": [
      {
        "content": "...",
        "source": "rule|reflection",
        "confidence": "low|medium|high"
      }
    ],
    "conflict_notes": [
      {"conflict": "...", "suggested_resolution": "..."}
    ]
  },
  "short_term_memory": {
    "recent_intents": ["..."],
    "recent_evidence_items": ["..."],
    "trend": "...",
    "short_term_constraints": ["..."]
  },
  "ranking_guidance": ["..."]
}

Rules:
- Behavior history is stronger than profile or persona text.
- Keep entries concise and evidence-grounded.
- source must follow the allowed values specified for each field.
- confidence must be one of {low, medium, high}.
- Output valid JSON only.
\end{lstlisting}

\end{agentpromptbox}

\begin{agentpromptbox}{Source-Conditioned Rank Agent Prompt}

\textbf{Role.}
The Source-Conditioned Rank Agent performs listwise reranking in the real retrieved-list recommendation-refinement setting. A collaborative recommender retrieves and orders the candidate items, and the Rank Agent outputs a complete permutation over them. The source order is provided as contextual rank information rather than a numerical score for fusion.

\textbf{System prompt.}
\begin{lstlisting}[style=promptstyle]
You are a source-conditioned listwise recommendation ranker.
A collaborative recommender ({source_name}) has retrieved and ordered the candidate
items. Its order is a strong collaborative prior, but it is not ground truth.
Your task is to output a full ranked list predicting the user's next interaction.

Use the source order as contextual rank information. Preserve it when user-specific
evidence is weak or ambiguous, and override it only when candidate/user evidence
clearly supports a different item. The next item may be an adjacent exploration
rather than a direct repetition of the user's dominant history category.
Give short decision rules, no long chain-of-thought. Output valid JSON only.
\end{lstlisting}

\textbf{User prompt structure.}
\begin{lstlisting}[style=promptstyle]
Produce the final ranking over ALL candidates, predicting the user's next interaction.
Output valid JSON only.

[sample_id] {sample_id}

A. [user_state]
   Selected stable preferences and profile hypotheses,
   short-term memory, and ranking_guidance when available.

   [recent_history]
   Recent interaction titles, ordered from older to newer.

B. [retrieval_context]
   The source ({source_name}) order as ranks.
   Rank 1 is the strongest source prior.
   No numerical source score is provided.

C. [candidate_states]
   For each candidate: candidate_id, title, brand, category, price, and attributes.

D. [candidate_relations]
   Deterministic relations computed from metadata and history, such as
   same_category_groups, same_brand_groups, near_duplicate_titles,
   continuation_type, and source_top_blockers.

[candidate_ids] {list of candidate ids}

Output JSON with EXACTLY this schema:
{
  "sample_id": "...",
  "ranking": ["...", "...", "..."],
  "top_reason": "...",
  "decision_rules": ["..."]
}

Rules:
- "ranking" MUST be a permutation containing every candidate_id exactly once.
- Treat source order as a strong prior, not as ground truth.
- Do not use numerical score fusion.
- Do not assume the next item simply repeats the most frequent history category.
- Output a full ranked list, not edit actions.
- Output valid JSON only.
\end{lstlisting}

\end{agentpromptbox}

\noindent\textbf{Ranking Context and Supervision.}
The source-conditioned ranking context includes up to four stable preferences, two profile hypotheses, and twelve recent interaction titles, together with the available short-term memory and ranking guidance. Although the prompt requests a short reason and decision rules, the source-conditioned SFT targets contain only \texttt{sample\_id} and the corrected full \texttt{ranking}. Rationale fields are not included in these supervised targets.

\begin{agentpromptbox}{Reflection Agent Prompt}

\textbf{Role.}
The Reflection Agent diagnoses observed ranking outcomes by contrasting the interacted item with the highest-ranked non-positive candidate. It extracts discriminative preference signals and produces structured updates to user, reflection, and collaborative item memory. Reflection is enabled during training replay and disabled for test samples.

\textbf{System prompt.}
\begin{lstlisting}[style=promptstyle]
You are a post-ranking diagnostic expert.
You do NOT rank candidates. Diagnose success or failure and produce transferable
preference corrections and memory update operations.
Do not reveal the correct item as a future ranking rule.
Output valid JSON only.
\end{lstlisting}

\textbf{User prompt structure.}
\begin{lstlisting}[style=promptstyle]
Diagnose the ranking by contrasting the positive item against
the highest-ranked non-positive candidate.

[sample_id] {sample_id}
[user_id] {user_id}

[user_memory]
{structured preference state}

[evidence_guidance]
{optional global evidence guidance}

[POSITIVE item]
{candidate id and compact metadata of the observed next item}

[TOP_NEGATIVE item]
{candidate id and compact metadata of the highest-ranked
non-positive candidate}

[rank_output]
ranking: {predicted ranking}
ground_truth_positive_id: {positive candidate id}
positive_rank: {position of the positive; 1 means success}
top_reason: {the ranker's short reason}

[current_reflection_memory]
{optional accumulated reflection guidance}

[task]
If the positive is ranked first, briefly confirm the discriminative
signal supporting the correct decision.
Otherwise, identify the specific signal separating the positive
from the distractor and the mistaken assumption behind the ranking.

Output JSON with EXACTLY this schema:
{
  "sample_id": "...",
  "reflection_type": "success|failure",
  "contrastive_insight": {
    "positive_vs_negative": "concrete distinction, <=25 words",
    "discriminative_signal": "transferable signal type",
    "why_ranker_failed": "specific mistaken assumption, <=20 words"
  },
  "rank_feedback": {
    "corrective_rule": "specific transferable rule",
    "training_use": "can_be_used_for_sft_or_dpo"
  },
  "memory_update_ops": [
    {
      "op": "add|revise|strengthen|weaken",
      "scope": "long_term|short_term|risk_rule|reflection_memory|item",
      "target_note_id": "candidate letter id; required for scope=item",
      "content": "concise transferable note",
      "confidence_delta": "small_positive|small_negative|none"
    }
  ]
}

Rules:
- Extract specific, discriminative guidance rather than generic preferences.
- For item-scoped updates, produce one note for the positive
  and one for the highest-ranked non-positive candidate.
- Anchor item notes to concrete user traits, behaviors,
  brand affinities, price tiers, or other specific attributes.
- Use candidate letter ids as item-update targets.
- Never reveal the answer as a rule such as "always rank X first."
- Output valid JSON only.
\end{lstlisting}

\end{agentpromptbox}

\noindent\textbf{Reflection and Memory Updates.}
The corrective rules and structured update operations provide reusable guidance for reflective experience retention. For item-scoped updates, candidate letter identifiers generated by the Reflection Agent are mapped to persistent item identifiers before memory consolidation. In the source-conditioned setting, reflection-derived knowledge can influence subsequent ranking contexts through memory, while reflection text is not included in the supervised ranking targets. The \texttt{training\_use} field is retained from the original prompt schema and does not imply that DPO is employed in our training pipeline.

\noindent\textbf{Shared Prompt Conventions.}
The templates request valid JSON outputs with explicit schemas and concise, structured responses. The ranking prompts discourage long chain-of-thought, while the Memory and Rank Agents prioritize behavior-supported preferences over weak profile or persona signals. For source-conditioned reranking, the source order is treated as a collaborative prior rather than ground truth or a numerical score-fusion signal.

\subsection{Analysis of Experience-Driven Competence Acquisition}
\label{app:rq5_scaling}

\noindent\textbf{Experimental Configuration.} We conduct training-data scaling experiments on CDs \& Vinyl and Industrial under the real retrieved-list setting, varying the proportion of experience-derived supervision from 0\% (prompt-only) to 100\% (fully trained). All variants share the same LLM backbone, collaborative architecture, and source-conditioned decision interface. The Rank Agent receives structured preference states, candidate metadata, and source-order context without access to raw source scores or current behavioral outcomes during inference. Only the Rank Agent is optimized through the parametric experience internalization procedure described in Section~\ref{sec:experience_internalization}.

\noindent\textbf{Behavioral Metrics.} Let $\mathcal{U}_{\mathrm{eval}}$ denote the recall-hit evaluation population, and let $c_{u,1}$, $\pi_{u,1}$, and $y_u$ denote the source top-ranked item, the agent's top-ranked item, and the observed positive item, respectively. We partition the evaluation population into source-correct and source-incorrect subsets:
\begin{equation}
    \begin{aligned}
        \mathcal{U}^{+}
        &= \{u\in\mathcal{U}_{\mathrm{eval}}:c_{u,1}=y_u\},\\
        \mathcal{U}^{-}
        &= \{u\in\mathcal{U}_{\mathrm{eval}}:c_{u,1}\neq y_u\}.
    \end{aligned}
\end{equation}
The numbers of harmful interventions (\textit{false damage}) and successful corrections (\textit{rescue}) are respectively defined as
\begin{equation}
    \begin{aligned}
        D &= \sum_{u\in\mathcal{U}^{+}}
        \mathbb{I}[\pi_{u,1}\neq y_u],\\
        S &= \sum_{u\in\mathcal{U}^{-}}
        \mathbb{I}[\pi_{u,1}=y_u].
    \end{aligned}
\end{equation}
Accordingly, the false-damage rate and net rescue are computed as
\begin{equation}
    \mathrm{FDR}=\frac{D}{|\mathcal{U}^{+}|},
    \qquad
    \mathrm{NR}=S-D.
    \label{eq:competence_behavior_metrics}
\end{equation}
These quantities provide an exact behavioral decomposition of the improvement in top-1 recommendation accuracy:
\begin{equation}
    \begin{aligned}
        \Delta\mathrm{R@1}
        &=
        \mathrm{R@1}_{\mathrm{AgentCR}}
        -
        \mathrm{R@1}_{\mathrm{Source}}\\
        &=\frac{S-D}{|\mathcal{U}_{\mathrm{eval}}|}.
    \end{aligned}
    \label{eq:competence_performance_decomposition}
\end{equation}
This decomposition connects recommendation effectiveness to the balance between beneficial corrections and harmful interventions.

\begin{table}[t]
\centering
\small
\setlength{\tabcolsep}{5pt}
\caption{Experience-driven competence acquisition under the real retrieved-list setting. The 0\% and 100\% variants correspond to prompt-only and fully trained \textsc{AgentCR}, respectively. FDR denotes the false-damage rate, and net rescue measures successful corrections minus harmful interventions.}
\label{tab:rq5_prompt_to_sft}
\begin{tabular}{lcccccc}
\toprule
\textbf{Dataset} & \textbf{Training Ratio} & \textbf{Source R@1} & \textbf{AgentCR R@1} & \textbf{$\Delta$R@1} & \textbf{FDR} & \textbf{Net Rescue} \\
\midrule
\multirow{2}{*}{CDs \& Vinyl} & 0\% & 0.2568 & 0.2256 & $-0.0312$ & 45.63\% & $-32$ \\
 & 100\% & 0.2568 & \textbf{0.2852} & $\mathbf{+0.0283}$ & \textbf{3.80\%} & $\mathbf{+29}$ \\
\midrule
\multirow{2}{*}{Industrial} & 0\% & 0.2939 & 0.2538 & $-0.0401$ & 48.89\% & $-135$ \\
 & 100\% & 0.2939 & \textbf{0.3289} & $\mathbf{+0.0350}$ & \textbf{16.16\%} & $\mathbf{+118}$ \\
\bottomrule
\end{tabular}
\vspace{-2mm}
\end{table}

\noindent\textbf{Effect of Accumulated Experience.} As shown in Figure~\ref{fig:rq5_scaling}, prompt-only \textsc{AgentCR} underperforms SASRec on both datasets despite having access to structured preference knowledge and collaborative priors. With only 10\% of the experience-derived training data, the learned policy already surpasses the source recommender on both datasets, while the full-data model achieves the highest observed R@1. These results demonstrate that effective recommendation decision competence can be acquired from behavioral experience without modifying the collaborative architecture.

\noindent\textbf{Improvement in Decision Reliability.} Table~\ref{tab:rq5_prompt_to_sft} further quantifies the behavioral improvements induced by experience internalization. On CDs \& Vinyl and Industrial, R@1 increases by 5.96 and 7.51 percentage points, respectively, accompanied by relative reductions in false-damage rate of 91.7\% and 66.9\%. Consequently, net rescue changes from $-32$ to $+29$ and from $-135$ to $+118$, respectively. These results indicate that experience internalization improves not only recommendation accuracy but also the reliability of agentic interventions, transforming initially detrimental ranking revisions into beneficial decision refinement.

\subsection{Analysis of Behavioral Evolution of Decision Competence}
\label{app:rq6_recoverability}

\noindent\textbf{Behavior-Level Evaluation Protocol.} We investigate how parametric experience internalization reshapes recommendation decision behaviors under the real retrieved-list setting. Following Appendix~\ref{app:rq5_scaling}, we categorize agentic decisions according to whether they preserve correct source decisions, introduce false damage, or successfully rescue source errors. In addition to the false-damage rate and net rescue defined in Eq.~\eqref{eq:competence_behavior_metrics}, we compute the preservation rate (PR) and rescue rate (RR) as
\begin{equation}
    \mathrm{PR}=1-\frac{D}{|\mathcal{U}^{+}|},
    \qquad
    \mathrm{RR}=\frac{S}{|\mathcal{U}^{-}|},
\end{equation}
where $\mathcal{U}^{+}$ and $\mathcal{U}^{-}$ denote the source-correct and source-incorrect evaluation populations, respectively. These metrics characterize two complementary dimensions of decision competence: retaining reliable recommendations and correcting existing recommendation errors.

\begin{table*}[t]
\centering
\scriptsize
\setlength{\tabcolsep}{5.0pt}
\renewcommand{\arraystretch}{1.12}
\caption{Behavioral evolution before and after parametric experience internalization under the real retrieved-list setting. Preservation and false damage are measured on source-correct instances, while rescue is measured on source-incorrect instances.}
\label{tab:behavioral_evolution_comparison}
\resizebox{\textwidth}{!}{%
\begin{tabular}{llccccccc}
\toprule
\textbf{Dataset}
& \textbf{Model Variant}
& \textbf{Preserve}
& \textbf{False Damage}
& \textbf{FD Rate}
& \textbf{Rescue}
& \textbf{Rescue Rate}
& \textbf{Net Rescue}
& \textbf{R@1} \\
\midrule
\multirow{2}{*}{CDs \& Vinyl}
& \textsc{AgentCR}$_{\mathrm{prompt}}$
& 143 / 263
& 120
& 45.63\%
& 88 / 761
& 11.56\%
& $-32$
& 0.2256 \\
& \textsc{AgentCR}$_{\mathrm{SFT}}$
& \textbf{253 / 263}
& \textbf{10}
& \textbf{3.80\%}
& 39 / 761
& 5.12\%
& \textbf{$+29$}
& \textbf{0.2852} \\
\midrule
\multirow{2}{*}{Industrial}
& \textsc{AgentCR}$_{\mathrm{prompt}}$
& 506 / 990
& 484
& 48.89\%
& 349 / 2,379
& 14.67\%
& $-135$
& 0.2538 \\
& \textsc{AgentCR}$_{\mathrm{SFT}}$
& \textbf{830 / 990}
& \textbf{160}
& \textbf{16.16\%}
& 278 / 2,379
& 11.69\%
& \textbf{$+118$}
& \textbf{0.3289} \\
\bottomrule
\end{tabular}%
}
\vspace{-2mm}
\end{table*}

\noindent\textbf{Behavioral Transformation through Experience Internalization.} Table~\ref{tab:behavioral_evolution_comparison} compares the source-relative decision behaviors of the prompt-only and experience-trained variants, with decision counts reconstructed from the evaluation populations and statistics in Table~\ref{tab:rq5_prompt_to_sft}. Although the prompt-only policy successfully corrects a considerable number of source errors, its interventions frequently overturn correct source decisions, resulting in negative net rescue on both datasets. After experience internalization, the preservation rate increases from 54.37\% to 96.20\% on CDs \& Vinyl and from 51.11\% to 83.84\% on Industrial. The reduction in harmful interventions substantially outweighs the decrease in successful corrections, transforming the overall effect of agentic interventions from negative to positive. This observation reveals that improved decision competence is associated with more selective interventions rather than simply making more corrections.

\noindent\textbf{Decomposing the Benefits of Experience Learning.} To quantify the respective contributions of decision preservation and correction, we extend the behavioral decomposition in Eq.~\eqref{eq:competence_performance_decomposition}. Let $D_{\mathrm{prompt}}$ and $D_{\mathrm{SFT}}$ denote the numbers of false damages before and after learning, and let $S_{\mathrm{prompt}}$ and $S_{\mathrm{SFT}}$ denote the corresponding rescue counts. The improvement induced by parametric experience internalization can be exactly expressed as
\begin{equation}
    \begin{aligned}
        \Delta_{\mathrm{learn}}\mathrm{R@1}
        &=
        \mathrm{R@1}_{\mathrm{SFT}}
        -
        \mathrm{R@1}_{\mathrm{prompt}}\\
        &=
        \frac{
            (D_{\mathrm{prompt}}-D_{\mathrm{SFT}})
            +
            (S_{\mathrm{SFT}}-S_{\mathrm{prompt}})
        }{N},
    \end{aligned}
    \label{eq:learning_behavior_decomposition}
\end{equation}
where $N$ denotes the number of evaluated recall-hit users. The two terms quantify the benefit of avoiding harmful interventions and the change in successful corrections, respectively.

\begin{table}[t]
\centering
\small
\setlength{\tabcolsep}{8pt}
\caption{Decomposition of R@1 improvements induced by parametric experience internalization. Changes are measured relative to the prompt-only variant.}
\label{tab:learning_behavior_decomposition}
\begin{tabular}{lcccc}
\toprule
\textbf{Dataset} & \textbf{Reduced FD} & \textbf{$\Delta$Rescue} & \textbf{Net Gain} & \textbf{$\Delta$R@1 (pp)} \\
\midrule
CDs \& Vinyl & $+110$ & $-49$ & $\mathbf{+61}$ & $\mathbf{+5.96}$ \\
Industrial & $+324$ & $-71$ & $\mathbf{+253}$ & $\mathbf{+7.51}$ \\
\bottomrule
\end{tabular}
\vspace{-2mm}
\end{table}

As shown in Table~\ref{tab:learning_behavior_decomposition}, the performance improvements are driven primarily by enhanced decision preservation. On CDs \& Vinyl, reducing false damage by 110 instances yields 61 additional correct top-1 decisions after accounting for the change in rescue count. Similarly, on Industrial, 324 fewer harmful interventions translate into a net gain of 253 correct decisions. These results highlight the importance of balancing the benefits and risks of revising existing recommendations, particularly when the source recommender already provides informative ranking priors.

\noindent\textbf{Source-Conditioned Error Recoverability.} We further investigate which source errors are most recoverable by the learned decision policy. Given a source-rank bucket $\mathcal{B}\subseteq\{2,\ldots,K\}$, we define the corresponding evaluation subset as
\begin{equation}
    \mathcal{U}_{\mathcal{B}}
    =
    \left\{
        u\in\mathcal{U}^{-}
        \mid
        \rho_u(y_u)\in\mathcal{B}
    \right\},
\end{equation}
where $\rho_u(y_u)$ denotes the original source rank of the observed positive item. The conditional rescue rate is computed as
\begin{equation}
    \mathrm{RR}(\mathcal{B})
    =
    \frac{
        \sum_{u\in\mathcal{U}_{\mathcal{B}}}
        \mathbb{I}[\pi_{u,1}=y_u]
    }{
        |\mathcal{U}_{\mathcal{B}}|
    }.
    \label{eq:conditional_rescue_rate}
\end{equation}
This metric characterizes the effectiveness of the learned policy in correcting source errors across different source-rank positions.

\begin{table*}[t]
\centering
\small
\setlength{\tabcolsep}{6pt}
\renewcommand{\arraystretch}{1.10}
\caption{Source-conditioned recoverability of recommendation errors. Near-miss rescue share denotes the proportion of successful corrections involving positives originally ranked second or third. The rescue-rate ratio compares the aggregated rescue rate at ranks 2--3 against that at ranks 6--10.}
\label{tab:source_error_recoverability}
\resizebox{\textwidth}{!}{%
\begin{tabular}{lcccc}
\toprule
\textbf{Dataset}
& \textbf{Rank-2 Rescue Rate}
& \textbf{Rank-6--10 Rescue Rate}
& \textbf{Near-Miss Rescue Share}
& \textbf{Rescue-Rate Ratio} \\
\midrule
CDs \& Vinyl
& 17.73\%
& 1.52\%
& 82.1\%
& $7.95\times$ \\
Kindle Store
& 33.04\%
& 5.92\%
& 66.7\%
& $4.72\times$ \\
Industrial
& 19.49\%
& 6.60\%
& 59.4\%
& $2.71\times$ \\
\bottomrule
\end{tabular}%
}
\vspace{-2mm}
\end{table*}

As illustrated in Figure~\ref{fig:rq6_recoverability} and summarized in Table~\ref{tab:source_error_recoverability}, successful corrections are concentrated among near-miss source errors across all three datasets. Positives originally ranked second or third account for 82.1\%, 66.7\%, and 59.4\% of all rescues on CDs \& Vinyl, Kindle Store, and Industrial, respectively. Their aggregated rescue rates are 7.95, 4.72, and 2.71 times those of positives at ranks 6--10. These results reveal that the acquired decision competence is particularly effective at refining recommendations among highly competitive candidates. Together with the behavioral decomposition, the observed recoverability pattern further characterizes the learned policy as a selective decision refiner that preserves reliable collaborative decisions while correcting recoverable errors.

\subsection{Additional Analysis of Learning Mechanisms}
\label{app:learning_mechanism_analysis}

\noindent\textbf{Ablation Configurations.} We investigate two factors underlying experience-driven competence acquisition: the availability of collaborative decision evidence and the construction of behavior-grounded supervision. Table~\ref{tab:learning_mechanism_variants} summarizes the configurations of the ablation variants evaluated in Section~\ref{subsec:rq3_ablation}. All variants operate on identical SASRec top-10 candidate lists and recall-hit evaluation populations. The comparison between NoSrc and Prompt isolates the contribution of explicit source-order information under prompt-based reasoning, while the remaining variants examine different strategies for parametric experience internalization.

\begin{table*}[t]
\centering
\small
\setlength{\tabcolsep}{5pt}
\renewcommand{\arraystretch}{1.12}
\caption{Configurations of the ablation variants for analyzing collaborative decision evidence and experience supervision.}
\label{tab:learning_mechanism_variants}
\begin{tabular}{
    p{0.19\textwidth}
    p{0.11\textwidth}
    p{0.20\textwidth}
    p{0.40\textwidth}
}
\toprule
\textbf{Model Variant}
& \textbf{Source Order}
& \textbf{Learning Signal}
& \textbf{Decision Mechanism} \\
\midrule
SASRec
& Original
& Source model
& Retains the original collaborative ranking. \\

\textsc{AgentCR}$_{\mathrm{NoSrc}}$
& No
& None
& Performs prompt-based reasoning without explicit source-order information. \\

\textsc{AgentCR}$_{\mathrm{Prompt}}$
& Yes
& None
& Performs source-conditioned reasoning without Rank Agent fine-tuning. \\

\textsc{AgentCR}$_{\mathrm{Point}}$
& Yes
& Pointwise supervision
& Learns individual user--item preference compatibility. \\

\textsc{AgentCR}$_{\mathrm{PosFirst}}$
& Yes
& Positive-first supervision
& Learns listwise targets with the positive item first and the remaining candidates randomly ordered. \\

\textsc{AgentCR}
& Yes
& Prior-preserving supervision
& Learns behavior-grounded listwise targets while preserving the relative ordering of unobserved candidates. \\
\bottomrule
\end{tabular}
\end{table*}

\noindent\textbf{Alternative Experience Supervision.} Given a recommendation experience $e_{u,t}$, we denote the decision context, observed positive item, and source-ordered candidate list by $x_{u,t}$, $y_{u,t}$, and $C_{u,t}$, respectively. We consider four supervision strategies that differ in how they transform sparse behavioral feedback into recommendation decision targets.

\noindent\textit{Top-1 Supervision.} The Rank Agent is trained to predict only the observed positive item:
\begin{equation}
    \widetilde{a}_{u,t}^{\mathrm{Top1}}
    =
    \operatorname{Format}(y_{u,t}).
    \label{eq:top1_supervision}
\end{equation}
During inference, the predicted item $\widehat{y}_{u,t}$ is placed first, and the remaining candidates are ordered according to the original collaborative prior:
\begin{equation}
    \pi_{u,t}^{\mathrm{Top1}}
    =
    (\widehat{y}_{u,t})
    \oplus
    C_{u,t}^{\setminus\widehat{y}_{u,t}}.
    \label{eq:top1_completion}
\end{equation}

\noindent\textit{Random-Tail Listwise Supervision.} The observed positive item is placed first, while the remaining candidates are randomly ordered:
\begin{equation}
    \widetilde{\pi}_{u,t}^{\mathrm{Random}}
    =
    (y_{u,t})
    \oplus
    \operatorname{Shuffle}
    \left(C_{u,t}^{\setminus y_{u,t}}\right).
    \label{eq:random_tail_supervision}
\end{equation}
This strategy provides complete ranking targets but introduces arbitrary ordering relations among candidates whose relative preferences are unobserved.

\noindent\textit{Teacher-Trace Supervision.} The Rank Agent learns to imitate ranking decisions generated by a teacher agent:
\begin{equation}
    \widetilde{a}_{u,t}^{\mathrm{Trace}}
    =
    \operatorname{Format}
    \left(\pi_{u,t}^{\mathrm{Teacher}}\right),
    \label{eq:teacher_trace_supervision}
\end{equation}
where $\pi_{u,t}^{\mathrm{Teacher}}$ denotes the teacher-generated ranking target. This strategy derives supervision from agent-generated decisions rather than explicitly preserving the original collaborative ranking structure.

\noindent\textit{Prior-Preserving Listwise Supervision.} Our approach constructs complete decision targets by promoting the observed positive item while retaining the relative ordering of all remaining candidates:
\begin{equation}
    \widetilde{\pi}_{u,t}^{\mathrm{Prior}}
    =
    (y_{u,t})
    \oplus
    C_{u,t}^{\setminus y_{u,t}}.
    \label{eq:prior_preserving_supervision_appendix}
\end{equation}
As formalized in Section~\ref{sec:experience_internalization}, this construction minimizes modifications to the source ranking subject to the observed behavioral constraint. It preserves informative collaborative structure without imposing arbitrary ordering relations, while maintaining a unified listwise decision interface throughout learning and inference.

\noindent\textbf{Controlled Experimental Configuration.} We compare the above supervision strategies on Kindle Store and Industrial under the real retrieved-list setting. All trained variants use the same Qwen3-8B backbone, 30K training examples, available input information, and matched optimization budgets. Evaluation is conducted on identical candidate lists and recall-hit user populations, allowing us to examine the effectiveness of different supervision constructions independently of training-data volume.
\begin{table}[t]
\centering
\small
\setlength{\tabcolsep}{6pt}
\caption{Comparison of experience supervision strategies under matched training budgets. All trained variants use the same 30K training examples. Top-1 SFT completes the predicted ranking using source order. The best results for each metric are highlighted in bold.}
\label{tab:matched_supervision_comparison}
\begin{tabular}{lcccccc}
\toprule
\multirow{2}{*}{\textbf{Training Strategy}} & \multicolumn{3}{c}{\textbf{Kindle Store ($N{=}669$)}} & \multicolumn{3}{c}{\textbf{Industrial ($N{=}3{,}369$)}} \\
\cmidrule(lr){2-4} \cmidrule(lr){5-7}
 & \textbf{R@1} & \textbf{R@5} & \textbf{N@5} & \textbf{R@1} & \textbf{R@5} & \textbf{N@5} \\
\midrule
SASRec & 0.3333 & 0.7474 & 0.5498 & 0.2939 & 0.7391 & 0.5226 \\
\midrule
Top-1 SFT & \textbf{0.4111} & 0.7608 & 0.5906 & \textbf{0.3087} & \textbf{0.7415} & \textbf{0.5307} \\
Random-Tail SFT & 0.4081 & 0.6846 & 0.5431 & 0.3013 & 0.6242 & 0.4601 \\
Trace SFT & 0.3871 & \textbf{0.8072} & \textbf{0.6095} & 0.2986 & 0.7112 & 0.5115 \\
Prior-Preserving SFT (Ours) & 0.4051 & 0.7578 & 0.5857 & 0.3048 & 0.7397 & 0.5278 \\
\bottomrule
\end{tabular}
\vspace{-2mm}
\end{table}

\noindent\textbf{Effect of Preserving Collaborative Structure.} As shown in Table~\ref{tab:matched_supervision_comparison}, prior-preserving supervision substantially improves broader ranking quality over Random-Tail SFT. Specifically, R@5 increases by 7.32 and 11.55 percentage points on Kindle Store and Industrial, accompanied by N@5 improvements of 4.26 and 6.77 percentage points, respectively. The improvements in N@5 are statistically significant. These results indicate that the effectiveness of listwise supervision depends on the quality of the ordering information encoded in the targets. Arbitrary ordering relations among unobserved candidates can degrade ranking quality, whereas retaining collaborative structure provides informative supervision beyond the observed positive item.

\noindent\textbf{Comparison with Alternative Supervision Strategies.} Compared with Trace SFT, prior-preserving supervision improves R@1 by 1.79 and 0.62 percentage points on Kindle Store and Industrial, respectively, with reported statistically significant differences ($p=0.036$ and $p=0.024$). Trace SFT nevertheless achieves stronger deeper-ranking performance on Kindle Store, indicating that teacher-generated decisions can provide useful ordering information. Top-1 SFT with source-order completion achieves comparable performance to our approach, with no statistically significant difference in R@1. Notably, both strategies incorporate the same principle of prioritizing observed behavioral outcomes while retaining existing collaborative structure. Their distinction lies in whether the complete ranking is explicitly learned or reconstructed through deterministic completion.

The matched-budget comparisons support prior preservation as an effective principle for experience internalization. Rather than introducing additional supervision over unobserved preferences arbitrarily, retaining informative existing decision structure enables behavioral experience to improve recommendation decisions while maintaining broader ranking quality.

\subsection{Selective Intervention Analysis}
\label{app:selective_intervention}

\noindent\textbf{Experimental Configuration.} Complementing the behavioral decomposition in Appendix~\ref{app:rq6_recoverability}, we investigate the frequency, magnitude, and effectiveness of the interventions performed by the learned decision policy. This analysis is conducted on 1,024 recall-hit users from CDs \& Vinyl under the real retrieved-list setting. All decisions are generated by the fully trained \textsc{AgentCR} using deterministic decoding and the original source-conditioned decision interface, without additional training or inference-time selection mechanisms.

\noindent\textbf{Characterizing Agentic Interventions.} Let $c_{u,1}$ and $\pi_{u,1}$ denote the original source top-ranked item and the agent-generated top-ranked item, respectively. We define the intervention magnitude as the original source rank of the candidate promoted by the agent:
\begin{equation}
    a_u=\rho_u(\pi_{u,1}),
    \label{eq:intervention_magnitude}
\end{equation}
where $\rho_u(\cdot)$ denotes the source-rank mapping. Based on $a_u$, we categorize agentic decisions into four intervention groups:
\begin{equation}
    \mathcal{B}(a_u)=
    \begin{cases}
        \mathrm{Preserve}, & a_u=1,\\
        \mathrm{Local}, & a_u=2,\\
        \mathrm{Medium}, & 3\leq a_u\leq5,\\
        \mathrm{Large}, & 6\leq a_u\leq10.
    \end{cases}
    \label{eq:intervention_categories}
\end{equation}
Unlike the error recoverability analysis, which groups instances according to the source rank of the observed positive item, this categorization directly characterizes the intervention behavior of the learned policy.

For each intervention category $\mathcal{B}$ with evaluation population $\mathcal{U}_{\mathcal{B}}$, we compute the beneficial and harmful intervention rates as
\begin{equation}
    \mathrm{BR}(\mathcal{B})
    =
    \frac{
        \sum_{u\in\mathcal{U}_{\mathcal{B}}}
        \mathbb{I}[c_{u,1}\neq y_u\land\pi_{u,1}=y_u]
    }{
        |\mathcal{U}_{\mathcal{B}}|
    },
    \label{eq:beneficial_intervention_rate}
\end{equation}
\begin{equation}
    \mathrm{HR}(\mathcal{B})
    =
    \frac{
        \sum_{u\in\mathcal{U}_{\mathcal{B}}}
        \mathbb{I}[c_{u,1}=y_u\land\pi_{u,1}\neq y_u]
    }{
        |\mathcal{U}_{\mathcal{B}}|
    },
    \label{eq:harmful_intervention_rate}
\end{equation}
where $y_u$ denotes the observed positive item. The conditional net effectiveness of interventions is therefore given by
\begin{equation}
    \Delta_{\mathcal{B}}\mathrm{R@1}
    =
    \mathrm{BR}(\mathcal{B})-\mathrm{HR}(\mathcal{B}).
    \label{eq:conditional_intervention_effectiveness}
\end{equation}

\begin{table*}[t]
\centering
\small
\setlength{\tabcolsep}{6pt}
\renewcommand{\arraystretch}{1.10}
\caption{Selectivity and effectiveness of agentic top-1 interventions on CDs \& Vinyl. Intervention magnitude is determined by the original source rank of the agent-generated top-ranked item. Beneficial rates (BR), harmful rates (HR), and net gains are computed within each intervention category.}
\label{tab:selective_intervention}
\resizebox{\textwidth}{!}{%
\begin{tabular}{lcccccccc}
\toprule
\textbf{Intervention Type}
& \textbf{Source Rank}
& \textbf{\#Users}
& \textbf{Proportion}
& \textbf{Rescue}
& \textbf{False Damage}
& \textbf{BR}
& \textbf{HR}
& \textbf{Net Gain (pp)} \\
\midrule
Preserve
& 1 & 924 & 90.2\%
& 0 & 0 & 0.0\% & 0.0\% & 0.0 \\
Local Intervention
& 2 & 56 & 5.5\%
& 25 & 4 & 44.6\% & 7.1\% & $+37.5$ \\
Medium Intervention
& 3--5 & 28 & 2.7\%
& 9 & 5 & 32.1\% & 17.9\% & $+14.3$ \\
Large Intervention
& 6--10 & 16 & 1.6\%
& 5 & 1 & 31.3\% & 6.3\% & $+25.0$ \\
\midrule
\textbf{All Interventions}
& 2--10 & 100 & 9.8\%
& 39 & 10 & 39.0\% & 10.0\% & $\mathbf{+29.0}$ \\
\bottomrule
\end{tabular}%
}
\vspace{-2mm}
\end{table*}

\noindent\textbf{Selectivity of the Learned Decision Policy.} As shown in Table~\ref{tab:selective_intervention}, \textsc{AgentCR} retains the original source top-1 decision for 90.2\% of the evaluation population, intervening in only 100 out of 1,024 instances. Furthermore, 56\% of these interventions promote the second-ranked source candidate, while only 16\% promote candidates originally ranked at positions 6--10. This distribution reveals that the learned policy predominantly retains existing top-1 decisions and concentrates its revisions on nearby alternatives supported by the collaborative prior.

\noindent\textbf{Effectiveness of Selective Interventions.} Among the 100 modified decisions, 39 successfully correct source errors, 10 introduce false damage, and 51 leave top-1 correctness unchanged. These interventions produce a net gain of 29 correct recommendations, corresponding to an overall R@1 improvement of 2.83 percentage points across the complete recall-hit population. Moreover, all three intervention categories exhibit positive conditional net gains, with local interventions achieving the largest improvement of 37.5 percentage points. Although the relatively small populations of medium and large interventions limit definitive comparisons across intervention magnitudes, their positive net gains indicate that the learned policy can also identify useful alternatives beyond the highest-ranked source candidates. Together, these results characterize the acquired decision competence as selective and effective top-1 refinement rather than indiscriminate replacement of existing recommendation decisions.

\subsection{Generality across LLM Backbones and Model Scales}
\label{app:cross_llm_backbone}

\noindent\textbf{Experimental Configuration.} Beyond the default Qwen3-8B backbone, we evaluate Qwen3-14B and Llama-3.1-8B-Instruct to investigate the applicability of experience-driven competence acquisition across model scales and families. Experiments are conducted on CDs \& Vinyl under both the real retrieved-list and CF-hard settings. All agentic variants within each setting share the same candidate lists, source-conditioned input format, decoding protocol, and evaluation metrics. For each backbone, the Rank Agent is independently optimized using the experience internalization procedure described in Section~\ref{sec:experience_internalization}, while retaining the original collaborative decision interface.

\begin{table*}[t]
\centering
\footnotesize
\setlength{\tabcolsep}{6pt}
\renewcommand{\arraystretch}{1.10}
\caption{Cross-backbone and cross-scale evaluation under the real retrieved-list setting on CDs \& Vinyl with 1,024 recall-hit users. The best results within each backbone are highlighted in bold.}
\label{tab:cross_llm_real_retrieved_cd}
\begin{tabular}{llccccc}
\toprule
\textbf{Backbone}
& \textbf{Variant}
& \textbf{R@1}
& \textbf{R@3}
& \textbf{R@5}
& \textbf{N@3}
& \textbf{N@5} \\
\midrule
SASRec
& Source
& 0.2568 & 0.5156 & 0.6797 & 0.4043 & 0.4722 \\
\midrule
\multirow{2}{*}{Qwen3-8B}
& Prompt
& 0.2256 & 0.4844 & 0.6641 & 0.3734 & 0.4476 \\
& SFT
& \textbf{0.2852} & \textbf{0.5195} & \textbf{0.6846}
& \textbf{0.4173} & \textbf{0.4856} \\
\midrule
\multirow{2}{*}{Qwen3-14B}
& Prompt
& 0.2314 & 0.5059 & \textbf{0.6953} & 0.3894 & 0.4670 \\
& SFT
& \textbf{0.2842} & \textbf{0.5186} & 0.6846
& \textbf{0.4163} & \textbf{0.4850} \\
\midrule
\multirow{2}{*}{Llama-3.1-8B-Instruct}
& Prompt
& 0.1807 & 0.4180 & 0.5830 & 0.3159 & 0.3838 \\
& SFT
& \textbf{0.2715} & \textbf{0.5186} & \textbf{0.6846}
& \textbf{0.4122} & \textbf{0.4808} \\
\bottomrule
\end{tabular}
\vspace{-2mm}
\end{table*}

\noindent\textbf{Competence Acquisition across Model Scales and Families.} As shown in Table~\ref{tab:cross_llm_real_retrieved_cd}, increasing the backbone size from Qwen3-8B to Qwen3-14B improves prompt-based R@1 only marginally, from 0.2256 to 0.2314, with both variants underperforming SASRec. Experience internalization improves their R@1 by 5.96 and 5.28 percentage points, respectively, resulting in comparable trained performance. Similarly, Llama-3.1-8B-Instruct exhibits the weakest prompt-based performance but achieves the largest R@1 improvement of 9.08 percentage points, increasing from 0.1807 to 0.2715. All three trained backbones outperform SASRec in R@1 and both reported NDCG metrics. These results indicate that increasing general-purpose model capacity alone does not necessarily yield effective recommendation decisions, whereas experience-driven learning provides substantial benefits across the evaluated model scales and families.

\begin{table*}[t]
\centering
\footnotesize
\setlength{\tabcolsep}{6pt}
\renewcommand{\arraystretch}{1.10}
\caption{Cross-backbone and cross-scale evaluation under the CF-hard setting on CDs \& Vinyl with 9,198 test users. The trained Qwen3-8B serves as the reference configuration. The best results within each backbone with paired prompt and SFT evaluations are highlighted in bold.}
\label{tab:cross_llm_cf_hard_cd}
\begin{tabular}{llccccc}
\toprule
\textbf{Backbone}
& \textbf{Variant}
& \textbf{R@1}
& \textbf{R@3}
& \textbf{R@5}
& \textbf{N@3}
& \textbf{N@5} \\
\midrule
SASRec
& Source
& 0.0276 & 0.0577 & 0.0757 & 0.0449 & 0.0526 \\
\midrule
Qwen3-8B
& SFT
& 0.4063 & 0.5490 & 0.6653 & 0.4880 & 0.5355 \\
\midrule
\multirow{2}{*}{Qwen3-14B}
& Prompt
& 0.1943 & 0.3678 & 0.5226 & 0.2936 & 0.3569 \\
& SFT
& \textbf{0.4569} & \textbf{0.5863} & \textbf{0.6973}
& \textbf{0.5312} & \textbf{0.5766} \\
\midrule
\multirow{2}{*}{Llama-3.1-8B-Instruct}
& Prompt
& 0.1642 & 0.3625 & 0.5219 & 0.2769 & 0.3421 \\
& SFT
& \textbf{0.4872} & \textbf{0.6136} & \textbf{0.7143}
& \textbf{0.5598} & \textbf{0.6009} \\
\bottomrule
\end{tabular}
\vspace{-2mm}
\end{table*}

\noindent\textbf{Competence Acquisition under Collaborative Hard Negatives.} Table~\ref{tab:cross_llm_cf_hard_cd} provides complementary evidence under the CF-hard setting. The experience-trained Qwen3-8B, Qwen3-14B, and Llama-3.1-8B-Instruct achieve R@1 of 0.4063, 0.4569, and 0.4872, respectively. Compared with their prompt-only counterparts, Qwen3-14B and Llama-3.1-8B-Instruct achieve R@1 improvements of 26.26 and 32.30 percentage points, accompanied by consistent gains across the remaining metrics. Notably, Llama-3.1-8B-Instruct achieves the strongest hard-negative discrimination performance after learning, despite its relatively weak prompt-based performance. Together with the real retrieved-list results, these findings support the applicability of experience-driven competence acquisition to both recommendation refinement and competitive candidate discrimination across independently adapted LLM backbones.

\subsection{Generality across Collaborative Retrieval Sources}
\label{app:source_swap_gru4rec}

\noindent\textbf{Experimental Configuration.} To investigate whether experience-driven competence acquisition generalizes beyond a specific collaborative recommender, we replace SASRec with GRU4Rec on CDs \& Vinyl under the real retrieved-list setting. GRU4Rec independently retrieves its own top-10 candidates from the full item corpus, and the corresponding source ordering is incorporated into the agent's decision context. We compare the original GRU4Rec ranking, prompt-only \textsc{AgentCR}, and experience-trained \textsc{AgentCR} on the same retrieved candidate lists across 724 recall-hit users. This configuration evaluates the adaptability of the proposed framework to different candidate distributions and collaborative ranking priors.

\begin{table*}[t]
\centering
\small
\setlength{\tabcolsep}{7pt}
\renewcommand{\arraystretch}{1.10}
\caption{Recommendation effectiveness under an alternative collaborative retrieval source on CDs \& Vinyl. GRU4Rec independently retrieves its top-10 candidates, and all methods are evaluated on the same 724 recall-hit users. The best results are highlighted in bold.}
\label{tab:source_swap_gru4rec}
\begin{tabular}{lccccc}
\toprule
\textbf{Method}
& \textbf{R@1}
& \textbf{R@3}
& \textbf{R@5}
& \textbf{N@3}
& \textbf{N@5} \\
\midrule
GRU4Rec
& 0.1727 & 0.4144 & 0.6160
& 0.3125 & 0.3959 \\
\textsc{AgentCR}$_{\mathrm{prompt}}$
& 0.1878 & 0.4406 & 0.6271
& 0.3318 & 0.4073 \\
\textsc{AgentCR}$_{\mathrm{SFT}}$
& \textbf{0.2445} & \textbf{0.4517} & \textbf{0.6340}
& \textbf{0.3638} & \textbf{0.4389} \\
\bottomrule
\end{tabular}
\vspace{-2mm}
\end{table*}

\noindent\textbf{Effectiveness under Alternative Collaborative Priors.} As shown in Table~\ref{tab:source_swap_gru4rec}, prompt-based collaborative reasoning improves R@1 from 0.1727 to 0.1878, accompanied by consistent gains across all remaining metrics. Parametric experience internalization further increases R@1 to 0.2445, yielding improvements of 5.67 and 7.18 percentage points over the prompt-only variant and the original GRU4Rec ranking, respectively. The benefits also extend beyond the first ranking position, with R@3 increasing from 0.4144 to 0.4517 and N@5 increasing from 0.3959 to 0.4389 relative to GRU4Rec. These results demonstrate that experience-driven decision learning remains effective when operating on alternative collaborative ranking priors and retrieved candidate distributions.

\noindent\textbf{Adaptability of Experience-Driven Decision Learning.} The observed improvements are consistent with the source-conditioned design of \textsc{AgentCR}, which represents collaborative rankings as contextual decision evidence rather than relying on model-specific numerical scores or internal representations. This common decision interface enables different source recommenders to contribute their collaborative knowledge to agentic reasoning, while the prior-preserving supervision mechanism provides a general means of incorporating behavioral outcomes into decision learning. Together with the cross-backbone results in Appendix~\ref{app:cross_llm_backbone}, these findings support the applicability of experience-driven competence acquisition across different LLM and collaborative recommendation configurations. Since changing the retrieval source also changes the recall-hit population, this experiment assesses framework adaptability rather than direct comparisons between source recommenders or zero-shot policy transfer.

\subsection{Validity Analysis of CF-Hard Evaluation}
\label{app:cfhard_sanity}

The CF-hard setting produces substantially larger performance improvements than the real retrieved-list setting because the candidate lists deliberately challenge SASRec with its own high-scoring negative items. To examine whether these improvements reflect content-dependent preference discrimination rather than evaluation artifacts, we conduct additional analyses of candidate position bias, semantic content dependence, and statistical reliability.

\noindent\textbf{Candidate Position Bias.} We examine whether the displayed position of the observed positive item introduces systematic shortcuts. Candidate presentation order is deterministically shuffled by sample identifier, and the positive-position distribution is evaluated across ten candidate slots. On CDs \& Vinyl and Industrial, the chi-square statistics are 15.09 and 6.65, respectively, both below the critical value of 16.92 with nine degrees of freedom at the 0.05 significance level. These results provide no statistically significant evidence against a uniform positive-position distribution, indicating that the observed improvements cannot readily be explained by fixed-position selection strategies.

\noindent\textbf{Content Dependence of Learned Decisions.} To examine whether the learned policy relies on meaningful candidate information, we conduct a controlled content-scrambling experiment on 2,400 CF-hard test instances from CDs \& Vinyl. Using the same trained Rank Agent, we compare the original input against a scrambled configuration that randomly permutes item-content blocks across candidate slots while retaining the original candidate positions and evaluation targets. This intervention disrupts the correspondence between candidate identity and semantic content without changing the underlying evaluation instances.

\begin{table}[t]
\centering
\small
\setlength{\tabcolsep}{6pt}
\renewcommand{\arraystretch}{1.10}
\caption{Content-dependence analysis on 2,400 CF-hard test instances from CDs \& Vinyl. Random ranking provides the theoretical reference for ten candidates with one positive item.}
\label{tab:cfhard_content_scramble}
\begin{tabular}{lcc}
\toprule
\textbf{Input Configuration}
& \textbf{R@1}
& \textbf{R@5} \\
\midrule
Original content
& \textbf{0.4067}
& \textbf{0.6533} \\
Scrambled content
& 0.1187
& 0.5150 \\
\midrule
Random ranking
& 0.1000
& 0.5000 \\
\bottomrule
\end{tabular}
\vspace{-2mm}
\end{table}

As shown in Table~\ref{tab:cfhard_content_scramble}, scrambling candidate content reduces R@1 from 0.4067 to 0.1187 and R@5 from 0.6533 to 0.5150, bringing both metrics close to their random-ranking references. The reduction in top-1 accuracy is statistically significant under paired McNemar testing ($z=21.8$). Since both configurations use identical model parameters and evaluation targets, the substantial performance degradation provides direct evidence that the learned decision policy depends on the correspondence between candidate identity and semantic content, rather than relying exclusively on positional or formatting shortcuts.

\noindent\textbf{Statistical Reliability of CF-Hard Improvements.} We further assess the reliability of the observed improvements over SASRec on the complete CDs \& Vinyl CF-hard evaluation set. Paired McNemar testing yields a test statistic of $z=55.2$, while paired bootstrap analysis produces a 95\% confidence interval of $[0.3668,0.3882]$ for the absolute R@1 improvement. These results provide statistical evidence for the effectiveness of the learned decision policy across the evaluated users. Combined with the position-bias and content-scrambling analyses, the findings support interpreting the CF-hard improvements as content-dependent preference discrimination under a controlled hard-negative setting, complementary to the naturally retrieved-list evaluation.

\begin{table}[t]
\centering
\small
\setlength{\tabcolsep}{8pt}
\caption{Statistical significance of the R@1 improvements achieved by \textsc{AgentCR} over SASRec. Confidence intervals are estimated through paired bootstrap resampling, and $p$-values are obtained from exact McNemar tests.}
\label{tab:agentcr_significance}
\begin{tabular}{lccc}
\toprule
\textbf{Dataset} & \textbf{$\Delta$R@1 (pp)} & \textbf{95\% CI (pp)} & \textbf{$p$-value} \\
\midrule
CDs \& Vinyl & $+2.83$ & $[1.56,\,4.20]$ & $3.8\times10^{-5}$ \\
Kindle Store & $+9.72$ & $[7.17,\,12.26]$ & $1.9\times10^{-13}$ \\
Grocery & $+6.05$ & $[3.15,\,9.20]$ & $1.1\times10^{-4}$ \\
Industrial & $+3.50$ & $[2.29,\,4.75]$ & $1.9\times10^{-8}$ \\
\bottomrule
\end{tabular}
\vspace{-2mm}
\end{table}

\subsection{Statistical Reliability of Recommendation Improvements}
\label{app:statistical_significance}

\noindent\textbf{Statistical Evaluation Protocol.} We assess the statistical reliability of the recommendation improvements achieved by \textsc{AgentCR} over SASRec across all four datasets under the real retrieved-list setting. For each recall-hit user $u$, let $b_u^{\mathrm{Source}}$ and $b_u^{\mathrm{AgentCR}}$ denote the binary indicators of correct top-1 recommendation decisions. The per-user improvement and overall R@1 gain are defined as
\begin{equation}
    d_u=b_u^{\mathrm{AgentCR}}-b_u^{\mathrm{Source}},
    \qquad d_u\in\{-1,0,1\},
\end{equation}
\begin{equation}
    \Delta\mathrm{R@1}
    =
    \frac{1}{N}\sum_{u=1}^{N}d_u,
\end{equation}
where $N$ denotes the number of evaluated recall-hit users. We employ user-level paired bootstrap resampling with 10,000 iterations to estimate the 95\% confidence intervals, retaining the paired recommendation outcomes of both methods in each resampled population.

We additionally conduct exact McNemar tests to assess the significance of the observed improvements. Following the behavioral decomposition in Appendix~\ref{app:rq5_scaling}, the discordant outcomes correspond to successful rescues ($S$) and false damages ($D$). Under the null hypothesis of equal marginal top-1 accuracy,
\begin{equation}
    S\mid(S+D)
    \sim
    \operatorname{Binomial}
    \left(S+D,\frac{1}{2}\right).
\end{equation}
This test directly examines whether the imbalance between beneficial corrections and harmful interventions is statistically significant.

\noindent\textbf{Statistical Evidence across Recommendation Domains.} As shown in Table~\ref{tab:agentcr_significance}, \textsc{AgentCR} achieves statistically significant R@1 improvements across all four datasets, with absolute gains ranging from 2.83 to 9.72 percentage points. All exact McNemar tests yield $p<0.001$, and all paired bootstrap confidence intervals remain strictly above zero. Particularly strong improvements are observed on Kindle Store and Grocery, with lower confidence bounds of 7.17 and 3.15 percentage points, respectively. These results provide complementary statistical evidence for the behavioral findings in Section~\ref{subsec:rq3_behavioral_evolution}: the learned decision policy produces significantly more beneficial corrections than harmful interventions across the evaluated recommendation domains. The reported statistical estimates characterize user-level uncertainty for fixed trained models under the recall-hit evaluation protocol, rather than variability across independent training runs.

\end{document}

%% file: math_commands.tex
\usepackage{amsmath,amsfonts,bm}

\def\eqref#1{equation~\ref{#1}}

\def\1{\bm{1}}

\DeclareMathAlphabet{\mathsfit}{\encodingdefault}{\sfdefault}{m}{sl}
\SetMathAlphabet{\mathsfit}{bold}{\encodingdefault}{\sfdefault}{bx}{n}

